\documentclass[12pt]{article}

\usepackage[margin=2.5cm]{geometry}
\usepackage{times}
\usepackage[utf8]{inputenc}
\usepackage[english]{babel}

\usepackage{amsmath,amssymb,amsthm,mathtools,bm,bbm,mathrsfs}
\usepackage{graphicx}
\usepackage{xcolor}
\usepackage{tikz}
\usetikzlibrary{arrows.meta}
\usepackage{subcaption}
\usepackage{multirow}
\allowdisplaybreaks[4]
\DeclareMathOperator*{\argmin}{arg\,min}

\DeclareMathOperator{\depth}{depth}

\DeclareMathOperator{\clip}{clip}
\newcommand{\R}{\mathbb R}
\newcommand{\E}{\mathbb E}
\newcommand{\Pp}{\mathbb P}
\newcommand{\cH}{\mathcal H}
\newcommand{\cX}{\mathcal X}
\newcommand{\cF}{\mathcal F}

\newcommand{\bxi}{\bm\xi}
\newcommand{\bs}{\bm s}

\usepackage[round,authoryear]{natbib}
\usepackage[colorlinks=true,linkcolor=blue,citecolor=blue,urlcolor=blue]{hyperref}
\usepackage{authblk}

\usepackage{setspace}
\numberwithin{equation}{section}

\newcommand{\papertitle}{Neural Network-Based Nonparametric Functional Regression under Anchored Tensor Representation}
\title{\bfseries\papertitle}
\author[1]{Shuhao Jiao\thanks{Corresponding author. shuhao.jiao@cityu.edu.hk}}
\author[2]{Ian W.\ McKeague}
\affil[1]{Department of Biostatistics, City University of Hong Kong}
\affil[2]{Department of Biostatistics, Columbia University}
\date{}

\begin{document}
\maketitle

\theoremstyle{plain}
\newtheorem{theorem}{Theorem}
\newtheorem{proposition}{Proposition}
\newtheorem{lemma}{Lemma}
\newtheorem{corollary}{Corollary}
\newtheorem{assumption}{Assumption}
\newtheorem{assumptionprime}{Assumption}
\renewcommand{\theassumptionprime}{\getrefnumber{ass:interaction-decay}\ensuremath{^{\prime}}}
\newtheorem{example}{Example}
\newtheorem{remark}{Remark}

\begin{abstract}
We study how accurately a feedforward neural network can estimate the regression functional relating a scalar response to a functional predictor.
To understand how interactions among the predictor's basis scores affect estimation, we use an anchored tensor representation in which each interaction term is a product of univariate H\"older functions that vanish at zero.
We allow interactions of arbitrarily high order and impose a decay condition on the collective strength of those involving later scores.
Under this condition and sub-Gaussian tail assumptions that allow the predictor to have unbounded support, we establish polynomial rates for the excess risk that are minimax optimal up to logarithmic factors.
The network size needed to attain these rates depends on smoothness and decay parameters that are typically unknown.
We therefore develop a complexity-penalized least-squares procedure for selecting the maximum network size from the data.
The resulting estimator attains the optimal polynomial rate using a grid of candidate sizes that grows logarithmically with the sample size.
We apply the theory to derive excess risk bounds for additive, quadratic and analysis of variance models with functional predictors.
Simulations illustrate how interaction structure affects estimation, and an application to near-infrared spectroscopy shows that our adaptive method can predict wheat protein content more accurately than competing methods.\\

\end{abstract}

\clearpage
\section{Introduction}

Predicting a scalar response from a curve is a well-studied problem in functional data analysis.
In terms of nonparametric regression modeling, however, this remains a challenging problem due to its infinite dimensional features.
To address this challenge, we propose a feedforward neural network
(FNN) approach.
For a sample of size \(N\), we consider the nonparametric regression model
\begin{equation}
Y_i=f_0(X_i)+\varepsilon_i,\qquad i=1,\ldots,N,
\label{eq:model}
\end{equation}
where \(Y_i\in\R\) is the response, \(X_i\) takes values in a real infinite-dimensional separable Hilbert space \(\cH\), \(f_0\colon\cH\to\R\) is the unknown conditional mean functional, and the error \(\varepsilon_i\) satisfies \(\E(\varepsilon_i| X_i)=0\). For \(X\in\cH\), let \(\xi_d=\langle X,\nu_d\rangle_{\cH}\) be its scores in a fixed orthonormal basis \(\{\nu_d\}_{d\geq1}\). Fix \(t\geq1\) and a positive square-summable sequence \(\bs=(s_d)_{d\geq1}\). On the input range \(|\xi_d|\leq ts_d\) for every \(d\), we use an \emph{anchored tensor representation} of the form
\begin{equation}
 f_0(X)=f_0(0)+\sum_{b\geq1}\theta_b(t)
                  \prod_{d\in U_b}h_{b,d}(\xi_d),
 \qquad h_{b,d}(0)=0.
 \label{repre}
\end{equation}
Here \(\theta_b(t)\in\R\), the \(h_{b,d}\) are univariate factor functions, and each \(U_b\) is a nonempty finite set of coordinate indices. The series converges uniformly on this range. We suppress the dependence of \(U_b\) and \(h_{b,d}\) on \(t\). Each product represents a joint effect that vanishes whenever a participating score is zero. In the wheat protein calibration example of model~\eqref{eq:model}, \(X_i\) is a wheat sample's near-infrared spectrum and \(Y_i\) is its laboratory-measured protein percentage. Accurate protein assessment informs the grain's suitability for different products and its price \citep{delwiche1998protein,long2013optical}, while calibrated spectroscopy provides rapid predictions from whole grain. Neural-network calibrations have shown promising predictive accuracy in grain studies \citep{buchmann2001performance}. %

Kernel methods and smooth basis expansions are classical tools for nonparametric functional regression \citep{ferraty2004nonparametric,lian2012convergence,chagny2016adaptive,reiss2017penalized}. Early neural-network methods developed functional multilayer perceptrons and basis representations of functional observations \citep{rossi2005functional,rossi2005representation}, while more recent approaches learn basis features or preserve functional structure in their input and hidden layers \citep{yao2021deep,thind2023deep,rao2023nonlinear}. Statistical guarantees for functional regression are studied in \citet{shi2025nonlinear,reinhardt2026statistical,zhou2026deep}, and related developments address functional responses and operator estimation \citep{liu2024deep,ruegamer2024functional} and repeated measurements \citep{yan2025deep}. See \citet{cao2025statistical} for a broader review.

However, in the existing literature on network-based functional nonparametric regression, excess-risk rates are typically sub-polynomial unless additional structural assumptions are imposed, as in functional generalized linear models \citep{zhou2026deep}. The difficulty in excess-risk analysis stems in part from neural-network approximation of functionals. In the Euclidean setting \(f\colon\mathbb R^D\to\mathbb R\), the target is typically assumed to belong to a smoothness class, such as a H\"older or Sobolev class. In the functional setting, however, analogous smoothness-based approximation bounds can decrease only logarithmically with network size \citep{song2023nonlinear,song2023smooth}.
Another direction is to control coordinate influence. \citet{jiao2027relu} extends coordinate-decay ideas from functional linear regression \citep{cai2006prediction,hall2007methodology} to neural-network approximation of smooth functionals, accounting jointly for score magnitudes and the target's sensitivity to each coordinate. However, when interactions are unrestricted, the uniform approximation bounds remain sub-polynomial even under exponential coordinate decay. These slow rates require large networks for accurate approximation, which in turn increases the estimation cost. %
More recently, a route to polynomial rates has been developed using sparse tensor-Legendre approximation with FrameNet architectures for holomorphic operators \citep{reinhardt2026statistical}. Under their uniform product design in a Riesz basis and a bounded holomorphic extension assumption, the scalar-response specialization gives an expected excess-risk bound \(O(N^{-(2r_{\rm in}-1)/(2r_{\rm in})+\epsilon})\), where \(\epsilon>0\) is arbitrarily small and \(r_{\rm in}>1\) controls the decay of the input coordinate ranges. This analyticity requirement goes beyond finite-order smoothness. Related minimax results for holomorphic classes are given by \citet{hoang2026minimax}.

Our main results provide a new perspective and deep insight into the difficulty of estimating nonlinear regression functionals through studying input interactions that may be of arbitrarily high order. Specifically, they quantify how the decay in the collective strength of interactions affects the rate at which the expected excess risk of a neural network estimator decreases with sample size. When interactions involving later basis scores are collectively weak, we can omit them with little loss of accuracy. The cost of approximating the remaining interactions depends on the H\"older smoothness of the factors and on how much they vary on the scale of their respective scores.

Under squared loss, excess risk measures the mean squared difference between a predictor and \(f_0\) under the input distribution. We therefore use the same measure to assess how well an FNN approximates \(f_0\). Increasing the network size, measured by the number of nonzero weights and biases, can reduce this approximation error but raises the statistical cost of fitting the network to a given sample.
This trade-off motivates our three main contributions.
\begin{itemize}
\item We quantify how factor smoothness and interaction strength affect the size of an FNN needed to achieve a given accuracy.
We establish a polynomial approximation rate that is optimal in the worst case up to logarithmic factors. %

\item We derive an excess risk bound for the FNN estimator under sub-Gaussian assumptions on the functional predictor and the noise.
To accommodate predictors with unbounded support, we let the input range of the FNN expand with sample size.
Our bound is minimax optimal up to logarithmic factors and quantifies how the convergence rate depends on the decay of interactions involving later scores.
When their collective strength decays sufficiently fast, the estimator matches the polynomial rate for estimating a univariate regression function with the same H\"older smoothness as the individual factors. %

\item We develop a complexity-penalized least-squares procedure that selects the maximum network size from just \(\lfloor\log_2 N\rfloor\) candidates.
The resulting estimator attains the optimal polynomial rate for excess risk without prior knowledge of factor smoothness or interaction decay.
\end{itemize}

Section~\ref{sec:main-results} establishes the minimax rate for excess
risk and shows how to attain it up to logarithmic factors by selecting
the network size from the data. Section~\ref{sec:examples} applies
the stochastic and approximation bounds from Section~\ref{sec:regression-network}
to three classes of functional regression models.
Sections~\ref{sec:simulation} and~\ref{sec:wheat-data}
report the simulations and the analysis of wheat spectra, respectively.
Section~\ref{sec:conclusion} concludes the paper.

\section{Main results}
\label{sec:main-results}

For nonnegative quantities \(a\) and \(b\), we write \(a\lesssim b\)
or equivalently \(b\gtrsim a\) if \(a\leq Cb\) for some constant
\(C>0\) independent of the sample size \(N\) and the maximum network
size \(S\). We write \(a\asymp b\) if both \(a\lesssim b\) and
\(a\gtrsim b\). Implicit constants may depend on fixed model and
network bounds. Subscripts indicate additional dependence.

\subsection{The FNN class and model assumptions}
\label{sec:anchored-fnn}

The anchored tensor representation \eqref{repre} describes how the
scores of \(X\) interact in \(f_0\). We fit an FNN directly to the
scores without specifying these interactions in advance. We use the
reference scales \(s_d\) to normalize the scores and to specify the
range of the expansion. For \(t\geq1\), write
\begin{equation}
 \cX_{\bs}=\{X\in\cH\colon|\xi_d|\leq s_d,\ d\geq1\},\qquad
 t\cX_{\bs}=\{X\in\cH\colon|\xi_d|\leq ts_d,\ d\geq1\}.
 \label{eq:score-input-range}
\end{equation}
Since \(\sum_{d\geq1}s_d^2<\infty\), each \(t\cX_{\bs}\) is compact
in \(\cH\) and the projections \(P_DX=\sum_{d=1}^D\xi_d\nu_d\)
converge to \(X\) uniformly on this set. For any fixed \(\beta>0\),
every continuous functional admits a uniformly convergent expansion
\eqref{repre} on \(t\cX_{\bs}\) with \(\beta\)-H\"older factors.

We divide each score by \(ts_d\) so that all FNN inputs lie in
\([-1,1]\) on \(t\cX_{\bs}\). Outside this range, we clip the
normalized scores to limit the influence of extreme values. We assume
\(|f_0(X)|\leq B\) for all \(X\in\cH\) and some fixed \(B>0\), so
clipping the output to \([-B,B]\) cannot increase the squared error
relative to \(f_0(X)\). With \(\clip_u(z)=\max\{-u,\min(u,z)\}\)
for \(u>0\), the predictor based on the first \(D\) scores is
\begin{equation}
 X\longmapsto\clip_B\{\Phi(z^{(0)})\},\qquad
 z_d^{(0)}=\clip_1\!\left(\frac{\xi_d}{ts_d}\right),
 \quad 1\leq d\leq D,
 \label{eq:clipped-network-class}
\end{equation}
where \(z^{(0)}=(z_1^{(0)},\ldots,z_D^{(0)})^\top\) and
\(\Phi\colon\R^D\to\R\) is an FNN with \(L\) hidden layers.
The normalization and clipping in \eqref{eq:clipped-network-class}
are fixed preprocessing steps, so \(1/(ts_d)\) is not a weight of \(\Phi\).
With weight matrices \(W_j\), hidden layer biases \(\bm b_j\) and
output bias \(b_{L+1}\), the network computes
\(z^{(j)}=\rho(W_jz^{(j-1)}+\bm b_j)\) for \(1\leq j\leq L\)
and returns \(\Phi(z^{(0)})=W_{L+1}z^{(L)}+b_{L+1}\).
The rectified linear unit (ReLU) activation \(\rho(u)=\max\{u,0\}\)
acts componentwise.

Let \(S_\Phi\) be the number of nonzero weights and biases in \(\Phi\).
For integers \(D\geq1\) and \(S\geq2\), let \(\cF_{S,t}^{(D)}\)
consist of the predictors in \eqref{eq:clipped-network-class} with
\(S_\Phi\leq S\), \(\depth(\Phi)=L\leq\mathsf L_S\) and all weights
and biases bounded in absolute value by a fixed \(B_w\geq1\).
Unless stated otherwise, we require
\begin{subequations}
\begin{equation}
 (\log S)^2\lesssim\mathsf L_S\lesssim(\log S)^a,
 \qquad a\geq2,
 \label{eq:depth-range}
\end{equation}
where \(a\) is fixed and the lower bound on
\(\mathsf L_S/(\log S)^2\) is sufficiently large.
We allow the input dimension to grow with \(S\) and define
\begin{equation}
 D_S=\left\lceil\exp\{(\log S)^2\}\right\rceil,\qquad
 \cF_{S,t}=\bigcup_{1\leq D\leq D_S}\cF_{S,t}^{(D)},
 \label{eq:input-dimension-limit}
\end{equation}
\end{subequations}
and we search the FNN estimator on $\cF_{S,t}$.
We restrict the input dimension to control the stochastic error in
fitting the FNN (see Section \ref{sec:regression-network}). The network has at most \(S\) nonzero input weights,
each of which can be assigned to any of the first \(D_S\) normalized
scores. For a sample of size \(N\), accounting for these choices
contributes a term of order \(S\log D_S/N\) to the stochastic error bound. If \(D_S\) grows too rapidly with \(S\), this term may not vanish as \(N\) increases. %
In deriving the approximation rate, we choose \(D\) to balance the
error from discarding scores beyond \(D\) against the error of approximating
the retained interactions with an FNN. For fixed model parameters, the
resulting \(D\) grows at most polynomially in \(S\). Since
\(D_S\geq S^{\log S}\), we have \(D/D_S\to0\) as \(S\to\infty\).
Thus the same cutoff accommodates these choices of \(D\) without
requiring prior knowledge of factor smoothness or interaction decay.

Before giving the main results, we introduce the following assumptions. The first assumption specifies the scales used in \eqref{eq:clipped-network-class}.
\begin{assumption}[Score scales]
\label{ass:reference-scales}
For $d\geq1$, the reference scales satisfy
\begin{equation}
 s_d>0,\qquad \sum_{d\geq1}s_d^2<\infty.
 \label{eq:reference-scales}
\end{equation}
\end{assumption}

We use sub-Gaussian bounds to control the tails of the projections
of \(X\) \citep{chen2021hanson} and of the error \(\varepsilon=Y-f_0(X)\)
given \(X\).

\begin{assumption}[Functional predictor and response]
\label{ass:statistical}
The predictor \(X\) is centered. For some nonnegative, self-adjoint,
trace-class operator \(\Gamma\colon\cH\to\cH\) and known \(C_a>0\),
\begin{align}
 \E\exp\{u\langle X,h\rangle_{\cH}\}
 &\leq\exp\{u^2\langle\Gamma h,h\rangle_{\cH}/2\},
 &&u\in\R,\quad h\in\cH,
 \label{eq:hilbert-subgaussian}\\
 \langle\Gamma\nu_d,\nu_d\rangle_{\cH}
 &\leq C_a^2s_d^2/\log(d+1), &&d\geq1.
 \label{eq:proxy-coordinate-decay}
\end{align}
The regression functional \(f_0\) is measurable and satisfies
\(\sup_{X\in\cH}|f_0(X)|\leq B\) for the output bound \(B\) in
\eqref{eq:clipped-network-class}. For a fixed \(\sigma>0\),
\(\E\{\exp(u\varepsilon)|X\}\leq\exp(\sigma^2u^2/2)\) for every \(u\in\R\).
\end{assumption}

We measure factor variation in \eqref{repre} relative to the scale
of each score. Write \(\beta=m+\delta\) with \(m\) a nonnegative
integer and \(0<\delta\leq1\). For an interval \(I\subseteq\R\), the class \(\mathcal H^\beta(I)\)
consists of functions on \(I\) with bounded continuous derivatives of orders
\(0,\ldots,m\) and a \(\delta\)-H\"older \(m\)-th derivative.
Write \(\|g\|_{\infty,A}=\sup_{x\in A}|g(x)|\) and
\([g]_{\delta,I}=\sup_{x,y\in I,\,x\ne y}|g(x)-g(y)|/|x-y|^\delta\),
omitting the domain when clear.
Define the variation scale of \(h_{b,d}\) on \(I=[-ts_d,ts_d]\) by
\begin{equation}
 \lambda_{b,d}
 =s_d\max\left\{\max_{1\leq j\leq m}
 (\|h_{b,d}^{(j)}\|_{\infty,I})^{1/j},
 ([h_{b,d}^{(m)}]_{\delta,I})^{1/\beta}\right\},
 \label{eq:factor-variation-scale}
\end{equation}
where \(h^{(0)}=h\) and an empty maximum is zero.
The order \(|U_b|\) of product \(b\) is the number of distinct scores it involves. Let
\(\lambda_{b,(\ell)}\) be its \(\ell\)-th largest variation scale.
For each \(t\), the next assumption bounds the collective strength
of interactions involving later scores and the variation of the
factors in each product.

\begin{assumption}[Interaction decay and factor variation]
\label{ass:interaction-decay}
Fix \(\beta,\kappa>0\), \(\varpi\in\R\) and \(\upsilon\geq0\).
Let \(C_t\geq1\) and \(L_t\geq L_0>0\) be nondecreasing in \(t\)
and common to the class, with
\begin{equation}
 \log C_t=o(t^2),\qquad \log L_t=o(t^2)\qquad(t\to\infty).
 \label{eq:coefficient-range-growth}
\end{equation}
For every \(t\geq1\), there exists an expansion \eqref{repre} on
\(t\cX_{\bs}\) with anchored factors \(h_{b,d}\in\mathcal H^\beta(\R)\)
such that, writing \(\theta_b=\theta_b(t)\),
\begin{align}
 &|h_{b,d}(x)|\leq1 \quad (|x|\leq ts_d,\ d\in U_b),
 \label{eq:mv-factor-range}\\
 &\left\{\sum_{b\colon\max U_b>D}|\theta_b|^{1/(\beta+1)}\right\}^{\beta+1}\leq C_t\max\{1,D\}^{-\kappa}\quad(D=0,1,\ldots),
 \label{eq:mv-coordinate-tail}\\
 &\lambda_{b,(\ell)}\leq L_t\sqrt{1+\log |U_b|}\,|U_b|^\varpi \ell^{-\upsilon}
 \quad(1\leq \ell\leq |U_b|).
 \label{eq:mv-factor-budget}
\end{align}
\end{assumption}

We next show how the smoothness and interaction conditions in
Assumption~\ref{ass:interaction-decay} determine the minimax excess risk
rate and guide the choice of network size.

\subsection{Minimax optimal excess risk rate of FNN estimator}
\label{sec:minimax}

Let \(\mathcal D_N=\{(X_i,Y_i)\}_{i=1}^N\) be an i.i.d.\ sample
from the joint distribution of \((X,Y)\) under model \eqref{eq:model},
and let \(P_X\) denote the law of \(X\). For \(\E Y^2<\infty\) and a square-integrable
predictor \(f\), write \(\mathcal R(f)=\E\{Y-f(X)\}^2\).
Writing \(\E_X\) for expectation under \(P_X\), we obtain from
\(f_0(X)=\E(Y|X)\) that
\begin{equation}
 \mathcal R(f)-\mathcal R(f_0)
 =\E_X\bigl[\{f(X)-f_0(X)\}^2\bigr]
 =\|f-f_0\|_{L^2(P_X)}^2.
 \label{eq:excess-risk}
\end{equation}
For an estimator \(\widehat f\) based on \(\mathcal D_N\), the expected excess risk is
\begin{equation}
 \E_{\mathcal D_N}\{\mathcal R(\widehat f)-\mathcal R(f_0)\}
 =\E_{\mathcal D_N}\|\widehat f-f_0\|_{L^2(P_X)}^2.
 \label{eq:expected-excess-risk}
\end{equation}
We estimate \(f_0\) by minimizing the empirical risk \(\mathcal R_N\)
over \(\cF_{S,t}\). Specifically,
we take a measurable least-squares estimator \(\widehat f_{S,t}\) satisfying
\begin{equation}
 \mathcal R_N(f)=\frac{1}{N}\sum_{i=1}^N\{Y_i-f(X_i)\}^2,
 \qquad
 \widehat f_{S,t}\in\argmin_{f\in\cF_{S,t}}\mathcal R_N(f).
 \label{eq:fixed-erm}
\end{equation}
Under Assumption~\ref{ass:reference-scales}, such a measurable minimizer exists.

To see how the maximum network size \(S\) affects excess risk, fix \(t\).
Adding and subtracting \(\inf_{f\in\cF_{S,t}}\mathcal R(f)\) and
using \eqref{eq:excess-risk} gives
\[
 \mathcal R(\widehat f_{S,t})-\mathcal R(f_0)
 =\left\{\mathcal R(\widehat f_{S,t})-\inf_{f\in\cF_{S,t}}\mathcal R(f)\right\}
 +\inf_{f\in\cF_{S,t}}\|f-f_0\|_{L^2(P_X)}^2.
\]
The first term measures the error from estimating the predictor
with a finite sample, and the second measures how well predictors
in \(\cF_{S,t}\) can approximate \(f_0\). The following proposition
uses \eqref{eq:fixed-erm} to bound the expected excess risk.
\begin{proposition}
\label{prop:least-squares-decomposition}
Let \(\mathcal D_N\) be an i.i.d.\ sample from \eqref{eq:model} with
\(\E(\varepsilon|X)=0\) and \(\E Y^2<\infty\). For fixed \(S\) and \(t\),
every measurable least-squares estimator \(\widehat f_{S,t}\) satisfying
\eqref{eq:fixed-erm} obeys
\begin{equation}
 \E_{\mathcal D_N}\|\widehat f_{S,t}-f_0\|_{L^2(P_X)}^2
 \leq\E_{\mathcal D_N}\{
       \mathcal R(f_0)-2\mathcal R_N(\widehat f_{S,t})
                         +\mathcal R(\widehat f_{S,t})\}
 +2\inf_{f\in\cF_{S,t}}\|f-f_0\|_{L^2(P_X)}^2.
 \label{eq:stochastic-approximation-decomposition}
\end{equation}
\end{proposition}
Increasing \(S\) can reduce the approximation error in
\eqref{eq:stochastic-approximation-decomposition}, but it also
increases the upper bound on the stochastic error. Balancing these
two bounds determines how the maximum network size \(S_N\) should
grow with \(N\).

Let \(Q_\varepsilon\) denote the conditional law of \(\varepsilon\)
given \(X\). We take suprema over the input laws \(P_X\), continuous
regression functionals \(f_0\) and conditional error laws \(Q_\varepsilon\)
that satisfy the stated assumptions with the same parameters and bounds. In the main results, implicit constants
may depend on \(a,\beta,\kappa,\varpi\) and are uniform in \(\upsilon\)
unless otherwise indicated.

Define
\[
 \vartheta=
 \begin{cases}
 \displaystyle\min\left\{\beta,\,
     \frac{\kappa}{\varpi-\upsilon+\max\{\upsilon,1,1/\beta\}},\,
     \frac{\kappa+1/2}{\varpi-\upsilon+1+1/\beta}\right\},
     & \upsilon\leq\varpi,\\[6pt]
 \beta, & \upsilon>\varpi .
 \end{cases}
\]
The following theorem gives the choice of \(S_N\) and the resulting
excess risk bound in terms of \(\vartheta\).

\begin{theorem}[Excess risk of the FNN estimator]
\label{thm:multiscale-polynomial-risk}
Under Assumptions~\ref{ass:reference-scales}--\ref{ass:interaction-decay},
one can choose a constant \(\varsigma_1>0\), \(t_N\asymp\sqrt{\log N}\) and
\begin{equation}
 S_N\asymp N^{\frac{1}{2\vartheta+1}}(\log N)^{\frac{\varsigma_1-a-1}{2\vartheta+1}},
 \label{eq:multiscale-tuned-size}
\end{equation}
so that, for all sufficiently large \(N\), the least-squares estimator
in \eqref{eq:fixed-erm} satisfies
\begin{equation}
 \sup_{P_X,f_0,Q_\varepsilon}
 \E_{\mathcal D_N}\|\widehat f_{S_N,t_N}-f_0\|_{L^2(P_X)}^2
 \lesssim N^{-\frac{2\vartheta}{2\vartheta+1}}(\log N)^{\frac{2(a+1)\vartheta+\varsigma_1}{2\vartheta+1}}.
 \label{eq:multiscale-polynomial-risk}
\end{equation}
\end{theorem}

Increasing \(t_N\) accommodates predictors with unbounded support.
A larger \(\vartheta\) allows the network to grow more slowly with
\(N\) while the risk decreases faster. The next theorem shows that
no estimator can improve on the polynomial rate in \eqref{eq:multiscale-polynomial-risk}.

\begin{theorem}[Minimax lower bound]
\label{thm:multiscale-statistical-match}
Under Assumptions~\ref{ass:reference-scales}--\ref{ass:interaction-decay}, the minimax excess risk
satisfies, for some \(\varsigma_2\geq0\) and all sufficiently large \(N\),
\begin{equation}
 \inf_{\widetilde f}
 \sup_{P_X,f_0,Q_\varepsilon}
 \E_{\mathcal D_N}\|\widetilde f-f_0\|_{L^2(P_X)}^2
 \gtrsim N^{-\frac{2\vartheta}{2\vartheta+1}}(\log N)^{\varsigma_2},
 \label{eq:multiscale-statistical-match}
\end{equation}
where the infimum is over
all measurable estimators \(\widetilde f\) based on \(\mathcal D_N\).
With \(\varsigma_1\) as in Theorem~\ref{thm:multiscale-polynomial-risk},
the logarithmic exponents satisfy
\(\frac{2(a+1)\vartheta+\varsigma_1}{2\vartheta+1}>\varsigma_2\).
\end{theorem}

The bounds in \eqref{eq:multiscale-polynomial-risk} and
\eqref{eq:multiscale-statistical-match} have the same polynomial
rate \(N^{-2\vartheta/(2\vartheta+1)}\). Thus the FNN attains the
minimax rate up to logarithmic factors.

\begin{figure}[!htb]
\centering
\begin{tikzpicture}[x=1cm,y=1cm,>=Stealth,font=\small,
   contour/.style={draw=rateblue,line width=1.25pt,line join=round},
   boundary/.style={draw=rategreen,line width=.95pt,dash pattern=on 4pt off 2pt},
   guide/.style={draw=black!55,densely dotted,semithick}]
 \definecolor{rateblue}{RGB}{26,78,133}
 \definecolor{rategreen}{RGB}{15,103,91}
 \begin{scope}
  \node at (2.15,3.93) {\textbf{(a)} Fixed \(\upsilon\)};
  \fill[rategreen!11] (0,1) -- (4.3,3) -- (4.3,3.4) -- (0,3.4) -- cycle;
  \draw[boundary] (0,1) -- (4.3,3);
  \draw[contour] (0,.48) -- (4.3,1.68);
  \draw[rateblue,->,shorten <=2pt] (.86,.72) -- node[below,inner sep=2pt] {\(\Delta\)} (2.924,.72);
  \draw[rateblue,->,shorten >=2pt] (2.924,.72) -- node[right,inner sep=2pt] {\(\vartheta_0\Delta\)} (2.924,1.296);
  \fill[rateblue] (.86,.72) circle (2pt) (2.924,1.296) circle (2pt);
  \node[rategreen] at (1.35,2.72) {\(\vartheta=\beta\)};
  \node[rateblue,rotate=15.59] at (1.53,1.19) {\(\vartheta=\vartheta_0\)};
  \node[below] at (0,0) {\(\upsilon\)};
  \draw[->] (0,0) -- (4.52,0) node[below] {\(\varpi\)};
  \draw[->] (0,0) -- (0,3.6) node[left] {\(\kappa\)};
 \end{scope}
 \begin{scope}[xshift=5.53cm]
  \node at (2.15,3.93) {\textbf{(b)} Fixed \(\varpi\)};
  \fill[rategreen!11] (0,3) -- (2.15,2) -- (4.3,2) -- (4.3,3.4) -- (0,3.4) -- cycle;
  \draw[boundary] (0,3) -- (2.15,2) -- (4.3,2);
  \draw[guide] (1.72,0) node[below,text=black] {\(\upsilon_*\)} -- (1.72,1.2);
  \draw[contour] (0,1.68) -- (1.72,1.2) -- (4.3,1.2);
  \fill[rateblue] (1.72,1.2) circle (2pt);
  \node[rateblue] at (3.02,.88) {\(\kappa=\vartheta_0\varpi\)};
  \node[rategreen] at (3,2.72) {\(\vartheta=\beta\)};
  \node[below] at (0,0) {\(0\)};
  \draw[->] (0,0) -- (4.72,0) node[below] {\(\upsilon\)};
  \draw (4.3,.07) -- (4.3,-.07) node[below,inner sep=1.5pt] {\(\varpi\)};
  \draw[->] (0,0) -- (0,3.6) node[left] {\(\kappa\)};
 \end{scope}
 \begin{scope}[xshift=11.06cm]
  \node at (2.15,3.93) {\textbf{(c)} Fixed \(\kappa\)};
  \fill[black!6] (0,0) -- (4.3,3) -- (4.3,0) -- cycle;
  \fill[rategreen!11] (0,0) -- (0,.55) -- (1.79167,1.8) -- (2.58,1.8) -- cycle;
  \draw[boundary] (0,.55) -- (1.79167,1.8) -- (2.58,1.8);
  \draw[black!58,semithick] (0,0) -- (4.3,3);
  \draw[guide] (1.43333,0) node[below,text=black] {\(\upsilon_*\)} -- (1.43333,3);
  \draw[contour] (0,2) -- (1.43333,3) -- (4.3,3);
  \fill[rateblue] (1.43333,3) circle (2pt);
  \node[rateblue] at (2.59,2.66) {\(\varpi=\kappa/\vartheta_0\)};
  \node[black!77] at (3.12,1.16) {\(\upsilon>\varpi\)};
  \node[rategreen] at (3.12,.68) {\(\vartheta=\beta\)};
  \node[below] at (0,0) {\(0\)};
  \draw[->] (0,0) -- (4.72,0) node[below] {\(\upsilon\)};
  \draw (4.3,.07) -- (4.3,-.07) node[below left,inner sep=1.5pt] {\(\kappa/\vartheta_0\)};
  \draw[->] (0,0) -- (0,3.6) node[left] {\(\varpi\)};
 \end{scope}
\end{tikzpicture}
\captionsetup{font=small}
\caption{The blue lines give the rate \(N^{-2\vartheta_0/(2\vartheta_0+1)}\)
up to logarithmic factors. The shaded regions give \(\vartheta=\beta\).
The blue lines have horizontal segments if \(\varpi>\upsilon_*\) in (b)
and \(\kappa>\vartheta_0\upsilon_*\) in (c).}
\label{fig:equal-risk-rates}
\end{figure}
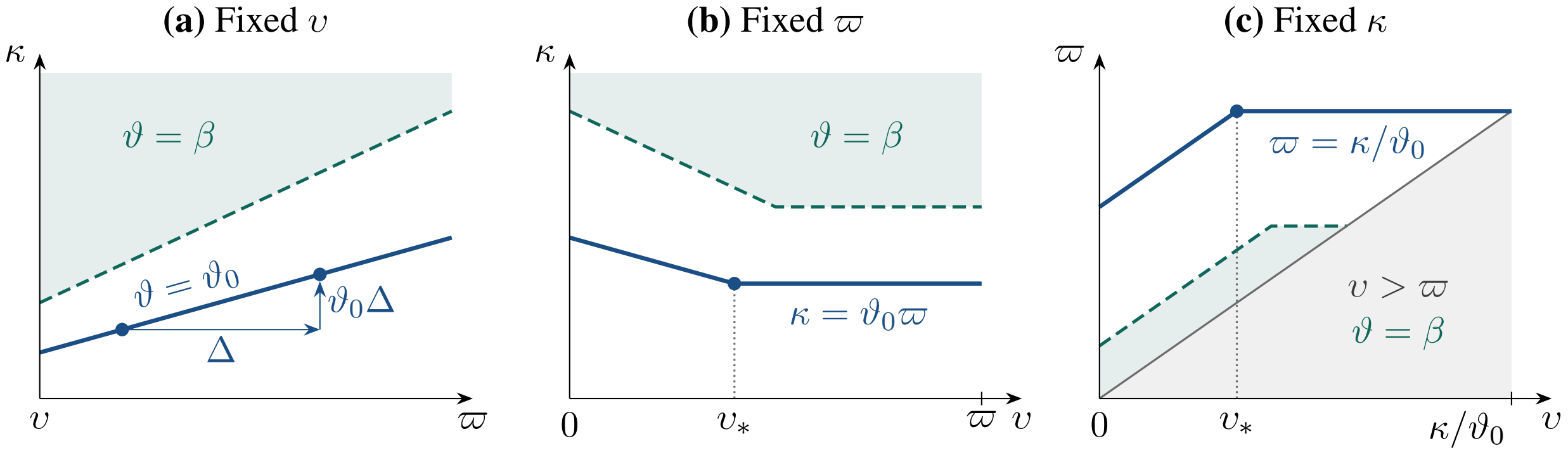

At fixed \(\beta\), faster coefficient decay (larger \(\kappa\)) or
tighter bounds on lower-ranked factors (larger \(\upsilon\)) can
offset greater variation in higher-order interactions (larger
\(\varpi\)). Figure~\ref{fig:equal-risk-rates} shows which combinations
of these parameters yield the same minimax rate up to logarithmic
factors. For \(0<\vartheta_0\leq\beta\)
and \(0\leq\upsilon\leq\varpi\), requiring both fractions defining
\(\vartheta\) to be at least \(\vartheta_0\) gives
\begin{equation}
 \vartheta\geq\vartheta_0
 \quad\Longleftrightarrow\quad
 \kappa\geq\vartheta_0\bigl(\varpi+\max\{\upsilon_*-\upsilon,0\}\bigr),
 \qquad
 \upsilon_*=\max\left\{1,\frac{1}{\beta},
                    1+\frac{1}{\beta}-\frac{1}{2\vartheta_0}\right\}.
 \label{eq:equal-risk-rates}
\end{equation}
For \(\vartheta_0<\beta\), equality on the right of
\eqref{eq:equal-risk-rates} traces the blue lines. In (a), moving
right by \(\Delta\) from the first dot slows convergence. Increasing
\(\kappa\) by \(\vartheta_0\Delta\) restores the original rate.
Along the sloping segments, raising \(\upsilon\) by \(\Delta\) allows
\(\kappa\) to fall by \(\vartheta_0\Delta\) in (b) or \(\varpi\) to
rise by \(\Delta\) in (c).

\begin{samepage}
The horizontal segments in (b) and (c) show that \emph{one factor
can determine the minimax rate}. Increasing \(\upsilon\) tightens
the bounds in \eqref{eq:mv-factor-budget} for \(\ell>1\) but leaves the
bound on the most variable factor unchanged. For
\(\upsilon_*\leq\upsilon\leq\varpi\), varying this factor alone suffices
to attain the lower bound. In this range,
\(\max\{\upsilon_*-\upsilon,0\}=0\) in \eqref{eq:equal-risk-rates},
so the blue lines satisfy \(\vartheta_0=\kappa/\varpi\) independently
of \(\upsilon\).
\par
\end{samepage}

Setting \(\vartheta_0=\beta\) in \eqref{eq:equal-risk-rates} gives
the dashed boundaries, with \(\upsilon_*=\max\{1/\beta,1+1/(2\beta)\}\).
Throughout the green regions the minimax rate matches that of
univariate \(\beta\)-H\"older regression up to logarithmic factors.
In the gray region, \(\upsilon>\varpi\), so the joint contribution
of the factors in each product becomes small enough to give
\(\vartheta=\beta\) for every \(\kappa>0\).

\subsection{Adaptive selection of network size}
\label{sec:adaptive}

Choosing \(S_N\) according to \eqref{eq:multiscale-tuned-size} requires
knowing \(\vartheta\), which is typically unknown in practice.
To solve this problem, we develop a complexity-penalized least-squares
approach that selects the maximum network size from the data and attains the optimal polynomial rate.

For \(N\geq2\), we consider the following \(\lfloor\log_2 N\rfloor\)
candidate size limits,
\begin{equation}
 \mathcal S_N=\{2^j\colon j=1,\ldots,\lfloor\log_2 N\rfloor\}.
 \label{eq:candidate-network-sizes}
\end{equation}
For each \(S\in\mathcal S_N\), we fit the least-squares
estimator \(\widehat f_{S,t}\) in \eqref{eq:fixed-erm} with the
corresponding cutoff \(D_S\) in \eqref{eq:input-dimension-limit}
and a common input range \(t\).

To balance approximation and stochastic errors, we select \(S\) by
minimizing the penalized empirical risk over \(\mathcal S_N\)
\citep[see also][]{vandegeer2001least}. The penalty reflects how
the stochastic error bound depends on the size limit \(S\) and the
depth limit \(\mathsf L_S\). For a common multiplier \(\tau_N>0\), we define
\begin{gather}
 \operatorname{pen}(S)=S\mathsf L_S\log S,\notag\\*
 \widehat S\in\argmin_{S\in\mathcal S_N}
 \left\{\mathcal R_N(\widehat f_{S,t})+\tau_N\operatorname{pen}(S)\right\},
 \qquad \widehat f_{\mathrm a}=\widehat f_{\widehat S,t}.
 \label{eq:adaptive-estimator}
\end{gather}
A larger size limit lowers the penalized empirical risk precisely
when the reduction in empirical risk exceeds the increase in
\(\tau_N\operatorname{pen}(S)\). This rule applies to any nonempty
finite deterministic set of integer sizes \(S\geq2\) and any common
deterministic \(t\geq1\).
The following theorem shows that the adaptive estimator in
\eqref{eq:adaptive-estimator} attains the same polynomial rate as in
Theorem~\ref{thm:multiscale-polynomial-risk} without prior knowledge of
\(\vartheta\).

\begin{theorem}[Adaptive excess risk]
\label{thm:multiscale-adaptive-rate}
Under Assumptions~\ref{ass:reference-scales}--\ref{ass:interaction-decay},
take \(t=t_N\) as in Theorem~\ref{thm:multiscale-polynomial-risk}
and \(\mathcal S_N\) as in \eqref{eq:candidate-network-sizes}.
For some \(\tau_N\asymp(\log N)/N\) independent of \(\vartheta\)
and all sufficiently large \(N\), the estimator in \eqref{eq:adaptive-estimator} satisfies
\begin{equation}
 \sup_{P_X,f_0,Q_\varepsilon}
 \E_{\mathcal D_N}\|\widehat f_{\mathrm a}-f_0\|_{L^2(P_X)}^2
 \lesssim N^{-\frac{2\vartheta}{2\vartheta+1}}(\log N)^{\frac{2(a+2)\vartheta+\varsigma_1}{2\vartheta+1}}.
 \label{eq:multiscale-adaptive-rate}
\end{equation}
\end{theorem}

The upper bound in \eqref{eq:multiscale-adaptive-rate} differs
from the bound in \eqref{eq:multiscale-polynomial-risk} by only
a factor of \((\log N)^{2\vartheta/(2\vartheta+1)}\). Thus the
adaptive estimator attains the minimax polynomial rate using only
\(\lfloor\log_2 N\rfloor\) fits and no prior knowledge of factor
smoothness or interaction decay.

\subsection{Interpreting the model assumptions}
\label{sec:interaction-decay}

We now explain how the assumptions control the range of the scores,
the contribution of later scores to \(f_0\) and the variation of
the factors within each interaction.

\emph{The range of the scores.}
Assumption~\ref{ass:reference-scales} allows the scales to decay
arbitrarily fast, since \eqref{eq:clipped-network-class} expresses each
score in units of its own scale. Assumption~\ref{ass:statistical}
relates these scales to the distribution of \(X\). In
\eqref{eq:hilbert-subgaussian}, \(\langle\Gamma h,h\rangle_{\cH}\)
bounds the variance of \(\langle X,h\rangle_{\cH}\). For centered
Gaussian \(X\), taking \(\Gamma\) to be its covariance operator
gives equality in \eqref{eq:hilbert-subgaussian}. In particular,
\eqref{eq:hilbert-subgaussian} and \eqref{eq:proxy-coordinate-decay}
give
\[
 \operatorname{sd}(\xi_d)\leq\frac{C_as_d}{\sqrt{\log(d+1)}},
 \qquad
 \Pp\{|\xi_d|>ts_d\}\leq 2(d+1)^{-t^2/(2C_a^2)}.
\]
The logarithmic term in \eqref{eq:proxy-coordinate-decay} makes these tail bounds summable over \(d\) for large \(t\). This lets us control the probability that any score exceeds its range without assuming independence among scores.

For predictors with unbounded
support, a common choice for $t_N$ is
\begin{equation}
 t_N=2C_a\sqrt{\log(6N^2)}.
 \label{eq:estimation-input-range}
\end{equation}
Write \(E_t=\{X\in t\cX_{\bs}\}\). For sufficiently large \(N\),
the union bound, integral comparison and \eqref{eq:estimation-input-range} give $\Pp(E_{t_N}^c)\le N^{-2}$.
Since both \(f_0\) and the fitted FNN are bounded in absolute
value by \(B\), inputs outside \(t_N\cX_{\bs}\) contribute at most
\(4B^2N^{-2}\) to the expected excess risk in
\eqref{eq:expected-excess-risk}. If \(X\in\cX_{\bs}\) almost
surely, we can use \(t=1\) for all network sizes.

\emph{The contribution of later scores.}
The decay of \(s_d\) alone says little about the effect of omitting
\(\xi_d\), since a factor in \eqref{repre} can vary substantially
over a short interval. Assumption~\ref{ass:interaction-decay}
controls this effect directly. At \(P_DX\), every product involving
a score beyond \(D\) vanishes because its corresponding factor
is zero. By \eqref{eq:mv-factor-range}, the absolute
contribution of each omitted product is at most \(|\theta_b(t)|\).
Applying \eqref{eq:mv-coordinate-tail} to these products gives,
for \(X\in t\cX_{\bs}\) and \(D\geq1\),
\begin{equation}
 \begin{aligned}
 f_0(P_DX)&=f_0(0)+\sum_{b\colon\max U_b\leq D}\theta_b(t)
              \prod_{d\in U_b}h_{b,d}(\xi_d),\\
 |f_0(X)-f_0(P_DX)|&\leq\sum_{b\colon\max U_b>D}|\theta_b(t)|
                       \leq C_tD^{-\kappa}.
 \end{aligned}
 \label{eq:main-anchored-split}
\end{equation}
The first \(D\) scores can form interactions of order at most \(D\).
Any product involving more than \(D\) distinct scores must therefore
involve a score with index greater than \(D\). By \eqref{eq:main-anchored-split},
\[
 \sum_{b\colon |U_b|>D}|\theta_b(t)|
 \leq \sum_{b\colon\max U_b>D}|\theta_b(t)|
 \leq C_tD^{-\kappa}.
\]
Thus \(\kappa\) controls the total absolute weight of high-order
interactions without imposing a maximum interaction order.

\emph{Variation within an interaction.}
Let \(S_{b,d}\) be the maximum number of nonzero weights and biases
allocated to approximating \(h_{b,d}\) on \(I=[-ts_d,ts_d]\).
For sufficiently large \(S_{b,d}\), the rescaled factor
\(u\mapsto h_{b,d}(ts_du)\) on \([-1,1]\) admits an FNN approximation
\(\widetilde h_{b,d}\) of size at most \(S_{b,d}\) satisfying
\begin{equation}
 \sup_{|u|\leq1}|h_{b,d}(ts_du)-\widetilde h_{b,d}(u)|
 \lesssim_\beta
 \left(\frac{\log S_{b,d}}{S_{b,d}}\right)^\beta
 \begin{cases}
 (t\lambda_{b,d})^\beta,
     & t\lambda_{b,d}\geq1 \text{ or } 0<\beta\leq1,\\
 t\lambda_{b,d},
     & t\lambda_{b,d}<1 \text{ and } \beta>1.
 \end{cases}
 \label{eq:factor-resolution-error}
\end{equation}

Thus $\lambda_{b,d}$ evaluates the approximation cost of $h_{b,d}$.
Setting \(\ell=1\) in \eqref{eq:mv-factor-budget} gives
\(\lambda_{b,(1)}\leq L_t\sqrt{1+\log |U_b|}\,|U_b|^\varpi\).
As the interaction order increases, the multiplier \(|U_b|^\varpi\)
grows if \(\varpi>0\), stays constant if \(\varpi=0\) and decreases
if \(\varpi<0\). Within each product, \(\upsilon\) determines how
many other factors can vary as rapidly as the first. When
\(\upsilon=0\), all factors have the same bound. When \(\upsilon>0\),
the bound for the \(\ell\)-th most variable factor is \(\ell^{-\upsilon}\)
times that for the first.

The approximation bound in \eqref{eq:factor-resolution-error}
uses the full interval \(I\), whose half-length in units of \(s_d\)
is \(t\). How much can the same factor vary over a change of one
standard deviation in \(\xi_d\)? By H\"older continuity for
\(\beta\leq1\) and the mean value theorem for \(\beta>1\),
\eqref{eq:factor-variation-scale} gives
\begin{equation}
 |h_{b,d}(x)-h_{b,d}(y)|
 \leq \left(\lambda_{b,d}\frac{|x-y|}{s_d}\right)^{\min\{1,\beta\}},
 \qquad x,y\in I.
 \label{eq:main-factor-increment}
\end{equation}
Since the indices in \(U_b\) are distinct positive integers, at
least half satisfy \(d\geq |U_b|/2\). For these indices,
\(|U_b|\leq 2d\leq(d+1)^2\), so \(\log(d+1)\gtrsim 1+\log |U_b|\).
By \eqref{eq:hilbert-subgaussian} and \eqref{eq:proxy-coordinate-decay},
\(\operatorname{sd}(\xi_d)/s_d\leq C_a/\sqrt{\log(d+1)}
\lesssim(1+\log |U_b|)^{-1/2}\). Using this upper bound for
\(|x-y|/s_d\) in \eqref{eq:main-factor-increment} yields
\[
 \sup_{\substack{x,y\in I\\ |x-y|\leq\operatorname{sd}(\xi_d)}}
 |h_{b,d}(x)-h_{b,d}(y)|
 \leq \left(\lambda_{b,d}\frac{\operatorname{sd}(\xi_d)}{s_d}
       \right)^{\min\{1,\beta\}}
 \lesssim \left(\frac{\lambda_{b,d}}{\sqrt{1+\log |U_b|}}\right)^{\min\{1,\beta\}}.
\]
For such a score, a change of fixed positive magnitude over one
standard deviation therefore requires \(\lambda_{b,d}\) to be at
least of order \(\sqrt{1+\log |U_b|}\).
Without this multiplier in \eqref{eq:mv-factor-budget}, setting
\(\varpi=\upsilon=0\) would give \(\lambda_{b,d}\leq L_t\), and variation over one standard deviation would then vanish as \(|U_b|\to\infty\) for fixed \(t\).
The multiplier \(L_t\) allows for greater factor variation as
the intervals \([-ts_d,ts_d]\) widen. Under
\eqref{eq:coefficient-range-growth}, the sub-Gaussian tail of \(X\)
offsets the growth of both \(L_t\) and the coefficient bound \(C_t\).

\subsection{Stochastic error and approximation error}
\label{sec:regression-network}

We bound the two terms on the right of
\eqref{eq:stochastic-approximation-decomposition}.
The stochastic error depends on the size of the FNN class, while
the approximation error depends on the interactions in \eqref{repre}.
These bounds lead to the excess risk rates in
Theorems~\ref{thm:multiscale-polynomial-risk} and~\ref{thm:multiscale-adaptive-rate}
for prescribed and data-driven network sizes, respectively.
Write \(\mathbb N_0=\{0,1,\ldots\}\), \(\mathbb N_+=\{1,2,\ldots\}\)
and \([n]=\{1,\ldots,n\}\) for \(n\in\mathbb N_+\).
We use \(x\wedge y=\min\{x,y\}\), \(x_+=\max\{x,0\}\) and \(\mathbf 1_E\) for the indicator of \(E\).

The following theorem bounds the stochastic error uniformly over
all input dimensions allowed by \eqref{eq:input-dimension-limit}.

\begin{theorem}
\label{thm:stochastic-error}
Suppose Assumptions~\ref{ass:reference-scales} and~\ref{ass:statistical} hold
and \(\mathsf L_S\gtrsim\log S\).
For deterministic \(t\geq1\) and \(S\geq2\), let
\begin{equation}
 \Delta_N(S)\coloneqq\frac{S\{\mathsf L_S\log S+\log N\}}{N}.
 \label{eq:fixed-budget-condition}
\end{equation}
Then every measurable least-squares estimator in \eqref{eq:fixed-erm} satisfies
\begin{equation}
 \E_{\mathcal D_N}\!\left[
 \mathcal R(f_0)-2\mathcal R_N(\widehat f_{S,t})
               +\mathcal R(\widehat f_{S,t})\right]
 \lesssim (B^2+\sigma^2)\Delta_N(S).
 \label{eq:stochastic-error-bound}
\end{equation}
\end{theorem}

The cost of selecting scores is included in \eqref{eq:fixed-budget-condition},
since \eqref{eq:input-dimension-limit} gives
\(S\log D_S/N\lesssim S(\log S)^2/N\lesssim S\mathsf L_S\log S/N\).
The stochastic error bound in \eqref{eq:stochastic-error-bound} is nondecreasing in
the maximum network size \(S\) when \(\mathsf L_S\) is nondecreasing. Retaining more scores
reduces the truncation bound in \eqref{eq:main-anchored-split} but may leave the FNN with many more interactions to approximate.
How much accuracy the FNN gains depends on the strength of these interactions and the variation of their factors.

For prediction, even a large approximation error on a set of small
probability may contribute little to excess risk. The following theorem shows how \(\vartheta\) governs the mean squared approximation error on \(t\cX_{\bs}\) and accounts separately for inputs outside
this range.

\begin{theorem}
\label{thm:multiscale-approximation-upper}
Suppose Assumptions~\ref{ass:reference-scales}--\ref{ass:interaction-decay}
hold and \(\mathsf L_S\gtrsim(\log S)^2\). Fix \(C_{\rm I}>0\).
For some \(\varsigma_1>0\) and all sufficiently large \(S\),
uniformly over admissible \(P_X\) and \(1\leq t\leq C_{\rm I}\sqrt{\log S}\),
\begin{equation}
 \sup_{f_0}
 \inf_{h\in\cF_{S,t}}\|f_0-h\|_{L^2(P_X)}^2
 \lesssim S^{-2\vartheta}(\log S)^{\varsigma_1}
       +4B^2P_X\{X\notin t\cX_{\bs}\}.
 \label{eq:l2-approximation-upper}
\end{equation}
\end{theorem}
The network construction underlying \eqref{eq:l2-approximation-upper} requires at most \(O((\log S)^2)\) hidden layers, which explains the lower bound on \(\mathsf L_S\).
The next theorem bounds the worst-case mean squared approximation error from below.

\begin{theorem}
\label{thm:multiscale-network-match}
Suppose Assumptions~\ref{ass:reference-scales}--\ref{ass:interaction-decay}
hold and \(\mathsf L_S\lesssim(\log S)^a\) for a fixed \(a\geq2\).
For all sufficiently large \(S\) and every \(t\geq1\),
\begin{equation}
 \sup_{P_X,f_0}
 \inf_{h\in\cF_{S,t}}\|f_0-h\|_{L^2(P_X)}^2
 \gtrsim \{S(\log S)^{a+1}\}^{-2\vartheta}.
 \label{eq:l2-approximation-lower}
\end{equation}
\end{theorem}
To compare \eqref{eq:l2-approximation-upper} and \eqref{eq:l2-approximation-lower},
assume \((\log S)^2\lesssim\mathsf L_S\lesssim(\log S)^a\) and choose
\(2C_a\sqrt{2\vartheta\log S}\leq t\leq C_{\rm I}\sqrt{\log S}\)
with \(C_{\rm I}\geq2C_a\sqrt{2\vartheta}\). Applying the union bound to the score tails in
Section~\ref{sec:interaction-decay} and summing by integral comparison gives
\begin{equation}
 \sup_{P_X}P_X\{X\notin t\cX_{\bs}\}
 \leq 6\exp\left\{-\frac{t^2}{4C_a^2}\right\}\leq 6S^{-2\vartheta}.
 \label{eq:approximation-range-tail}
\end{equation}
Substituting the upper bound in \eqref{eq:approximation-range-tail}
into \eqref{eq:l2-approximation-upper} gives an upper bound of order \(S^{-2\vartheta}(\log S)^{\varsigma_1}\), since
\(\varsigma_1\geq0\). This matches the lower bound in \eqref{eq:l2-approximation-lower}
up to a factor of \((\log S)^{\varsigma_1+2(a+1)\vartheta}\).

\section{Classical functional regression models}
\label{sec:examples}

\subsection{Functional additive regression}
\label{sec:additive}

In functional additive regression, each score contributes a separate
term with coefficient \(a_d\) and univariate function \(h_d\). The model is given by
\begin{equation}
 Y=f_0(X)+\varepsilon,\qquad f_0(X)=c+\sum_{d\geq1}a_dh_d(\xi_d).
 \label{eq:raw-additive-model}
\end{equation}
\citet{muller2008functional} use functional principal component scores. Here we
use scores in a fixed orthonormal basis. For the additive and quadratic
models, we control the truncation error by imposing the additional upper bound
\begin{equation}
 s_d\leq C_s d^{-\alpha_s},\qquad d\geq1,\quad C_s>0,\quad \alpha_s>1/2.
 \label{eq:model-scale-envelope}
\end{equation}
Assume \(|a_d|\lesssim d^{-\tau_{\mathrm a}}\)
for some \(\tau_{\mathrm a}>1\). With \(\beta>0\) as in Section~\ref{sec:anchored-fnn},
assume \(h_d(0)=0\) and \(\|h_d\|_{\beta,\R}\leq1\), where
\[
\|g\|_{\beta,I}=\max\left\{\max_{0\leq j\leq m}\|g^{(j)}\|_{\infty,I},
                       [g^{(m)}]_{\delta,I}\right\}.
\]

Put \(\ell_0=\min\{1,\beta\}\) and define
\[
 \kappa_{\mathrm a}=\tau_{\mathrm a}+\ell_0\alpha_s-1,\qquad
 \vartheta_{\mathrm a}=\min\{\beta,\kappa_{\mathrm a}\},\qquad
 \varsigma_{\mathrm a}=(\beta+1)\mathbf1_{\{|\kappa_{\mathrm a}-\beta|<(\beta+1)/4\}}.
\]
The exponent \(\kappa_{\mathrm a}\) controls the truncation error,%
while \(\kappa\) in
Assumption~\ref{ass:interaction-decay} controls the coefficient
tail in \eqref{eq:mv-coordinate-tail}.
Anchoring and the unit H\"older norm bound give \(|h_d(x)|\leq |x|^{\ell_0}\).
For \(U_b=\{d\}\), take \(h_{b,d}(x)=h_d(x)/(ts_d)^{\ell_0}\) and
\(\theta_b(t)=a_d(ts_d)^{\ell_0}\). Then \eqref{eq:mv-factor-range}
holds, and the upper bound on \(s_d\) in \eqref{eq:model-scale-envelope} gives
\begin{equation}
 |\theta_b(t)|\lesssim t^{\ell_0}d^{-(\kappa_{\mathrm a}+1)}.
 \label{eq:additive-coefficient-envelope}
\end{equation}
For \(j\in\{1,\ldots,m\}\cup\{\beta\}\), the term of order \(j\)
in \eqref{eq:factor-variation-scale} is at most
\(s_d(ts_d)^{-\ell_0/j}\leq\max\{1,C_s\}\).
Since \(|U_b|=\ell=1\), taking
\(L_t=\max\{1,C_s\}\) verifies \eqref{eq:mv-factor-budget}.
When \(\kappa_{\mathrm a}>\beta\), substituting the upper bound in
\eqref{eq:additive-coefficient-envelope} into the left side of
\eqref{eq:mv-coordinate-tail} gives
\[
 \left\{\sum_{b\colon\max U_b>D}|\theta_b(t)|^{1/(\beta+1)}\right\}^{\beta+1}
 \lesssim t^{\ell_0}
 \left(\sum_{d>D}d^{-(\kappa_{\mathrm a}+1)/(\beta+1)}\right)^{\beta+1}
 \lesssim_{\beta,\kappa_{\mathrm a}} t^{\ell_0}\max\{1,D\}^{-(\kappa_{\mathrm a}-\beta)} .
\]
Thus Assumption~\ref{ass:interaction-decay} holds with
\(\kappa=\kappa_{\mathrm a}-\beta\) and \(C_t\) a sufficiently large
constant times \(t^{\ell_0}\).
The following corollary gives the excess risk rate for all
\(\tau_{\mathrm a}>1\), including the case \(\kappa_{\mathrm a}\leq\beta\).

\begin{corollary}
\label{cor:additive-model-risk}
Suppose Assumptions~\ref{ass:reference-scales} and~\ref{ass:statistical}
hold for \eqref{eq:raw-additive-model} and the scales satisfy
\eqref{eq:model-scale-envelope}. Assume \(|a_d|\lesssim d^{-\tau_{\mathrm a}}\)
with \(\tau_{\mathrm a}>1\), \(h_d(0)=0\) and \(\|h_d\|_{\beta,\R}\leq1\)
for every \(d\geq1\). Under both depth bounds in
\eqref{eq:depth-range}, take \(t_N\) as in
\eqref{eq:estimation-input-range} and, for sufficiently large \(N\),
choose
\begin{equation*}
 S_N\asymp N^{\frac{1}{2\vartheta_{\mathrm a}+1}}
 (\log N)^{\frac{4\vartheta_{\mathrm a}+2\varsigma_{\mathrm a}+\beta-a-1}{2\vartheta_{\mathrm a}+1}}.
\end{equation*}
Then \(\widehat f_{S_N,t_N}\) satisfies
\begin{equation}
 \E_{\mathcal D_N}\|\widehat f_{S_N,t_N}-f_0\|_{L^2(P_X)}^2
 \lesssim_\beta N^{-\frac{2\vartheta_{\mathrm a}}{2\vartheta_{\mathrm a}+1}}
 (\log N)^{\frac{2(a+3)\vartheta_{\mathrm a}+2\varsigma_{\mathrm a}+\beta}{2\vartheta_{\mathrm a}+1}}.
 \label{eq:additive-model-risk}
\end{equation}
\end{corollary}

\subsection{Functional quadratic regression}

With intercept \(c\), linear coefficients \(a_{d,\rm lin}\) and quadratic
coefficients \(q_{d,e}\), the functional quadratic model \citep{yao2010functional} is
\begin{equation}
 Y=f_0(X)+\varepsilon,\qquad
 f_0(X)=c+\sum_{d\geq1}a_{d,\rm lin}\xi_d+\sum_{d,e\geq1}q_{d,e}\xi_d\xi_e.
 \label{eq:quadratic-model}
\end{equation}
The quadratic functional \(f_0\) may be unbounded. In this subsection
we use only the conditions on \(X\) and \(\varepsilon\) in
Assumption~\ref{ass:statistical}.
Assume \(q_{d,e}=q_{e,d}\) and, for a fixed \(A_{\mathrm q}>0\), impose the coefficient bound
\begin{equation}
 |c|+\sum_d|a_{d,\rm lin}|+\sum_{d,e}|q_{d,e}|\leq A_{\mathrm q}.
 \label{eq:quadratic-coefficient-mass}
\end{equation}
By \eqref{eq:quadratic-coefficient-mass},
\(\sum_d a_{d,\rm lin}^2+\sum_{d,e}q_{d,e}^2\leq A_{\mathrm q}^2\).
For every \(X\in\cH\), Parseval's identity and the Cauchy--Schwarz
inequality give
\(
 \sum_d |a_{d,\rm lin}\xi_d|\leq A_{\mathrm q}\|X\|_{\cH},\
 \sum_{d,e}|q_{d,e}\xi_d\xi_e|\leq A_{\mathrm q}\|X\|_{\cH}^2.
\)
Thus both series in \eqref{eq:quadratic-model} converge absolutely.

On \(t\cX_{\bs}\), write \(\xi_d=ts_d z_{d,t}\). The factors \(z_{d,t}\)
and \(z_{d,t}^2\) satisfy \eqref{eq:mv-factor-range}, and the linear and
quadratic coefficients become \(ta_{d,\rm lin}s_d\) and \(t^2q_{d,e}s_ds_e\).
To obtain factors in \(\mathcal H^\beta(\R)\) as in \eqref{repre},
multiply \(z\) and \(z^2\) by a smooth function of compact support
equal to one on \([-1,1]\). This leaves the expansion on
\(t\cX_{\bs}\) unchanged.
For \(0<\beta<\alpha_s\), put \(p=1/(\beta+1)\). The upper bound in
\eqref{eq:model-scale-envelope} gives \(\sum_d s_d^{1/\beta}<\infty\).
Since \(\max\{d,e\}>D\) requires \(d>D\) or \(e>D\), we have
\(\sum_{\max\{d,e\}>D}(s_ds_e)^{1/\beta}
\leq 2(\sum_e s_e^{1/\beta})\sum_{d>D}s_d^{1/\beta}\).
Applying H\"older's inequality with exponents \(1/p\) and \(1/(1-p)\)
and using this bound together with \eqref{eq:quadratic-coefficient-mass} gives
\begin{equation}
 \begin{aligned}
 \left\{\sum_{d>D}|ta_{d,\rm lin}s_d|^p+
 \sum_{\max\{d,e\}>D}|t^2q_{d,e}s_ds_e|^p\right\}^{1/p}
 &\leq A_{\mathrm q} t^2\left(1+2\sum_e s_e^{1/\beta}\right)^\beta
       \left(\sum_{d>D}s_d^{1/\beta}\right)^\beta\\
 &\lesssim_{\beta,\alpha_s} A_{\mathrm q} t^2\max\{1,D\}^{-(\alpha_s-\beta)}.
 \end{aligned}
 \label{eq:quadratic-coefficient-tail}
\end{equation}
For any fixed \(\beta>0\), rescaling in \eqref{eq:factor-variation-scale}
gives \(\lambda_{b,d}\lesssim_\beta t^{-1}\). Since \(\ell\leq2\), take
\(L_t=L_0\) with \(L_0\) at least \(2^\upsilon\) times the implicit
constant. With \(\varpi=0\), this verifies \eqref{eq:mv-factor-budget}.
Combining the unit factor bounds with the coefficient bound in
\eqref{eq:quadratic-coefficient-tail} gives Assumption~\ref{ass:interaction-decay}
for \(f_0\) with \(0<\beta<\alpha_s\),
\(\kappa=\alpha_s-\beta\) and \(C_t\) a sufficiently large constant
times \(t^2\).
Since the quadratic functional can be unbounded, the following corollary
allows the output clipping level to grow with the sample size.

\begin{corollary}
\label{cor:quadratic-model-risk}
Suppose that Assumptions~\ref{ass:reference-scales}--\ref{ass:interaction-decay}
hold for \eqref{eq:quadratic-model} under \eqref{eq:model-scale-envelope}
and \eqref{eq:quadratic-coefficient-mass},
with Assumption~\ref{ass:statistical} restricted to its conditions on
\(X\) and \(\varepsilon\).
For \(t_N\) in \eqref{eq:estimation-input-range}, take
\(B=B_N=A_{\mathrm q}(1+C_s^2t_N^2)\),
\(\mathsf L_S=\lceil c_{\rm q}\log S\rceil\) for sufficiently large fixed \(c_{\rm q}\), and
\[
 S_N\asymp N^{\frac{1}{2\alpha_s+1}}
       (\log N)^{\frac{4\alpha_s-2}{2\alpha_s+1}}.
\]
Then, for all sufficiently large \(N\), the estimator in \eqref{eq:fixed-erm} satisfies
\begin{equation}
 \E_{\mathcal D_N}\|\widehat f_{S_N,t_N}-f_0\|_{L^2(P_X)}^2
 \lesssim_{\alpha_s} N^{-\frac{2\alpha_s}{2\alpha_s+1}}
          (\log N)^{\frac{12\alpha_s+2}{2\alpha_s+1}}.
 \label{eq:quadratic-model-risk}
\end{equation}
\end{corollary}

\subsection{Functional regression with Sobolev ANOVA interactions}
\label{sec:anova}

In the anchored ANOVA model,
\begin{equation}
 Y=f_0(X)+\varepsilon,\qquad
 f_0(X)=c+\sum_U f_U(\bxi_U),
 \label{eq:anova-model}
\end{equation}
the sum runs over all nonempty finite sets \(U\subseteq\mathbb N_+\),
and \(\bxi_U=(\xi_d)_{d\in U}\).
To measure smoothness on the scale of each score, put
\(G_U(\boldsymbol z_U)=f_U((s_dz_d)_{d\in U})\) for
\(\boldsymbol z_U\in\R^U\). For \(r\in\mathbb N_+\), let
\(\mathcal V_r=\{g\in W^{r,2}(\R)\colon g(0)=0\}\), where
\(W^{r,2}(\R)\) consists of square-integrable functions whose weak
derivatives through order \(r\) are square-integrable. The squared norm in the Hilbert tensor
product \(\mathcal V_r^{\otimes |U|}\) is
\begin{equation}
 \|G_U\|_{\mathcal V_r^{\otimes |U|}}^2
 =\sum_{\boldsymbol\alpha\in\{0,\ldots,r\}^{U}}
     \int_{\R^U}|\partial^{\boldsymbol\alpha}
           G_U(\boldsymbol z_U)|^2\,d\boldsymbol z_U ,
 \label{eq:anova-global-norm}
\end{equation}
where \(\partial^{\boldsymbol\alpha}\) denotes the mixed weak
derivative of order \(\alpha_d\) in each coordinate \(d\in U\).
We use the weighted anchored norm of \citet{dick2014infinite} with
\(\mathcal V_r\) as the univariate space. We impose a decay condition
on the coordinate weights to control interactions involving later
scores, regardless of the maximum interaction order.

\begin{assumption}[Weighted anchored Sobolev space]
\label{ass:anova-sobolev}
Let \(\gamma_1\geq\gamma_2\geq\cdots\geq0\). If infinitely many
weights are positive, assume
\begin{equation}
 \gamma_d\asymp d^{-\varrho},\qquad 1<\varrho<\infty .
 \label{eq:anova-weight-decay}
\end{equation}
If only finitely many weights are positive, set \(\varrho=\infty\).
For \(\gamma_1>0\), choose \(Q\in\mathbb N_+\cup\{\infty\}\) with
\(Q\leq\#\{d\colon\gamma_d>0\}\). Otherwise set \(Q=0\).
Define the interaction weights by
\begin{equation}
 \gamma_U=\mathbf 1\{|U|\leq Q\}\prod_{d\in U}\gamma_d .
 \label{eq:anova-product-weights}
\end{equation}
If \(\gamma_U=0\), we require \(f_U\equiv0\) in \eqref{eq:anova-model},
or equivalently \(G_U\equiv0\).
For \(\gamma_U>0\), \(G_U\in \mathcal{V}_r^{\otimes |U|}\), and for a
fixed constant \(A>0\),
\begin{equation}
 |c|^2+\sum_{U\colon\gamma_U>0}
       \frac{\|G_U\|_{\mathcal{V}_r^{\otimes |U|}}^2}{\gamma_U}\leq A^2 .
 \label{eq:anova-weighted-sobolev}
\end{equation}
\end{assumption}

Let \(\mathcal F_{\rm A}\) consist of the functionals in
\eqref{eq:anova-model} satisfying Assumption~\ref{ass:anova-sobolev}
and \(\|f_0\|_{\infty,\cH}\leq B\).
For every \(Q\geq1\), including \(Q=\infty\),
Assumption~\ref{ass:anova-sobolev} implies Assumption~\ref{ass:interaction-decay}
on \(\mathcal F_{\rm A}\) with \(\beta=\kappa=\{(2r\wedge\varrho)-1\}/4\).
Combining the stochastic error bound in Theorem~\ref{thm:stochastic-error}
with the approximation bound for \(\mathcal F_{\rm A}\) yields the following excess risk rates
for both bounded and unbounded interaction orders.

\begin{corollary}
\label{cor:anova-risk}
Suppose Assumptions~\ref{ass:reference-scales}, \ref{ass:statistical}
and~\ref{ass:anova-sobolev} hold for \eqref{eq:anova-model} with \(Q\geq1\).
Assume both depth bounds in \eqref{eq:depth-range}.
For finite \(Q\), put \(m_Q=Q-1+Q\mathbf 1\{\varrho=2r\}\).
For \(x\geq e\) and a sufficiently large constant \(C_{\rm A}>0\), define
\[
H_Q(x)=
 \begin{cases}
  (\log x)^{(2r\wedge\varrho)(m_Q+2)+Q\{(2r\wedge\varrho)-1\}/2}, & Q<\infty,\\
  \exp\{C_{\rm A}(\log x)^{3/4}\}, & Q=\infty,\ \varrho\ne 2r,\\
  \exp\{C_{\rm A}(\log x)^{5/6}\}, & Q=\infty,\ \varrho=2r.
 \end{cases}
\]
With \(t_N\) as in \eqref{eq:estimation-input-range}, choose
\begin{equation}
 S_N\asymp\left\{\frac{N H_Q(N)}{(\log N)^{a+1}}\right\}^{1/\{1+(2r\wedge\varrho)\}}.
 \label{eq:anova-tuned-size}
\end{equation}
For all sufficiently large \(N\), the estimator in \eqref{eq:fixed-erm}
satisfies the following bounds uniformly over the input and noise
laws in Assumption~\ref{ass:statistical}.

\textup{(i) Finite interaction order (\(Q<\infty\)).}
\begin{equation}
 \sup_{f_0\in\mathcal F_{\rm A}}
 \E_{\mathcal D_N}\|\widehat f_{S_N,t_N}-f_0\|_{L^2(P_X)}^2
 \lesssim
 N^{-\frac{2r\wedge\varrho}{1+(2r\wedge\varrho)}}
 (\log N)^{\frac{(2r\wedge\varrho)(m_Q+a+3)+Q\{(2r\wedge\varrho)-1\}/2}{1+(2r\wedge\varrho)}}.
 \label{eq:anova-finite-risk}
\end{equation}

\textup{(ii) Unbounded interaction order (\(Q=\infty\)).}
For the constant \(C_{\rm A}>0\) in \(H_\infty\),
\begin{equation}
 \sup_{f_0\in\mathcal F_{\rm A}}
 \E_{\mathcal D_N}\|\widehat f_{S_N,t_N}-f_0\|_{L^2(P_X)}^2
 \lesssim N^{-\frac{2r\wedge\varrho}{1+(2r\wedge\varrho)}}
 \begin{cases}
  \exp\{C_{\rm A}(\log N)^{3/4}\}, & \varrho\ne 2r,\\
  \exp\{C_{\rm A}(\log N)^{5/6}\}, & \varrho=2r.
 \end{cases}
 \label{eq:anova-unbounded-risk}
\end{equation}
\end{corollary}

Even when \(Q\) is finite, \(f_0\) may depend on infinitely many
scores. To assess the optimality of Corollary~\ref{cor:anova-risk},
we derive lower bounds for both finite and unbounded interaction orders.

\begin{proposition}[Minimax lower bounds for Sobolev ANOVA regression]
\label{prop:anova-optimality}
Suppose Assumptions~\ref{ass:reference-scales}, \ref{ass:statistical}
and~\ref{ass:anova-sobolev} hold with \(Q\geq1\). Write
\[
 \mathfrak R_N
 =\inf_{\widetilde f}\sup_{P_X,Q_\varepsilon}\sup_{f_0\in\mathcal F_{\rm A}}
 \E_{\mathcal D_N}\|\widetilde f-f_0\|_{L^2(P_X)}^2,
\]
where the infimum is over all measurable estimators based on
\(\mathcal D_N\). For all sufficiently large \(N\), the following bounds hold.

\textup{(i) Finite interaction order (\(Q<\infty\)).}
For every fixed \(Q\),
\begin{equation}
 \mathfrak R_N\gtrsim
 N^{-\frac{2r\wedge\varrho}{1+(2r\wedge\varrho)}}
 \begin{cases}
  (\log N)^{\frac{2r(Q-1)}{2r+1}}, & \varrho>2r,\\
  (\log N)^{\frac{2r(2Q-1)-Q(r-1/2)}{2r+1}}, & \varrho=2r,\\
  (\log N)^{\frac{\varrho(Q-1)-Q\min\{1,r-1/2\}}{1+\varrho}}, & 1<\varrho<2r.
 \end{cases}
 \label{eq:anova-finite-lower}
\end{equation}

\textup{(ii) Unbounded interaction order (\(Q=\infty\)).}
Put \(\mu_r=\min\{1,r-1/2\}\) and, for \(x>e\), define
\[
\psi_{r,\varrho}(x)=
 \begin{cases}
 x^{(\varrho-\mu_r)/(2\varrho-\mu_r)}, & \varrho<2r,\\
 x^{(3r+1/2)/(5r+1/2)}, & \varrho=2r,\\
 x^{2r/(2r+\varrho)}(\log x)^{-(r-1/2)/(2r+\varrho)}, & \varrho>2r .
 \end{cases}
\]
Then \(\log x=o(\psi_{r,\varrho}(x))\) and \(\psi_{r,\varrho}(x)=o(x)\)
as \(x\to\infty\). For some \(c_{\rm A}>0\),
\begin{equation}
 \mathfrak R_N\gtrsim
 N^{-\frac{2r\wedge\varrho}{1+(2r\wedge\varrho)}}
 \exp\{c_{\rm A}\psi_{r,\varrho}(\log N)\}.
 \label{eq:anova-minimax-lower}
\end{equation}
\end{proposition}

Together, Corollary~\ref{cor:anova-risk} and Proposition~\ref{prop:anova-optimality}
show that the FNN attains the optimal polynomial rate. When infinitely many scores enter the model, this rate depends on how fast their weights decay.

\emph{Comparison with finite-dimensional ANOVA regression.}
Fix \(1\leq Q\leq D<\infty\) and set
\(\gamma_d=\mathbf 1\{d\leq D\}\) in Assumption~\ref{ass:anova-sobolev},
so that \(\varrho=\infty\). This restricts \eqref{eq:anova-model}
to interactions of order at most \(Q\) among the first \(D\) scores.
Take independent scores \(\xi_d\) uniform on
\([-s_d\ell_d,s_d\ell_d]\) for \(d\leq D\), where
\(\ell_d=\min\{1,C_a/\sqrt{\log(d+1)}\}\), and set \(\xi_d=0\)
for \(d>D\). Under this design and independent Gaussian noise,
our upper and lower bounds recover the minimax rate of \citet{lin2000tensor},
\begin{equation}
 \left\{\frac{N}{(\log N)^{Q-1}}\right\}^{-2r/(2r+1)} .
 \label{eq:anova-design-minimax}
\end{equation}
The excess risk bound for our FNN estimator in \eqref{eq:anova-finite-risk}
matches \eqref{eq:anova-design-minimax} up to a logarithmic factor.%

\section{Simulation}
\label{sec:simulation}

\subsection{Simulation design}
\label{sec:simulation-design}

We study how interaction structure affects excess risk as the sample size
and maximum network size increase. The three targets depend only on the first
32 scores and have Lipschitz factors \((\beta=1)\). We take \((\kappa,\varpi)=(1,2)\) as the baseline. For
\((3,2)\), we use the baseline factors and let the interaction weights
decay faster across blocks. For \((1,4)\), we use the baseline weights and
oscillatory factors to study how greater factor variation affects the
approximation of retained interactions.

In all settings, we generate \(\xi_d=\sigma_{X,d}Z_d\) with score standard deviations \(\sigma_{X,d}=d^{-1.2}\)
and independent \(Z_d\sim\operatorname{Normal}(0,1)\), and use \(s_d=d^{-1}\).
The first score enters the main effect and every interaction through
the odd factor function \(g_1(u)=\clip_1(2u)\). The other scores are
grouped into \(B_2=\{2,3,4\}\) and \(B_j=\{2^{j-1}+1,\ldots,2^j\}\)
for \(j=3,\ldots,5\). The blocks contain more scores as \(j\) increases, and their coefficients \(\theta_{j,\rm sim}=2^{-(j-2)\kappa}\) decrease.
Let \(h_{j,d}\) denote the factor for score \(d\in B_j\) in block
product \(j\), and let \(F(v)=\Pp(|Z_1|\leq v)\).
Let \(F^{-1}\) denote the corresponding quantile function.
For \(v\in[0,1]\) and \(k\in\{1,7\}\), define
\(\psi_k(v)=1-|1-kv+2\lfloor kv/2\rfloor|\).
\begin{center}
\begin{tikzpicture}[x=7cm,y=2.1cm,>=Stealth,font=\small]
 \draw[black!40,densely dotted] (0,1) -- (1,1);
 \draw[->] (0,0) -- (1.06,0) node[right] {\(v\)};
 \draw[->] (0,0) -- (0,1.17) node[above] {\(\psi_k(v)\)};
 \draw (-0.012,1) node[left] {\(1\)} -- (0.012,1);
 \node[below] at (0,0) {\(0\)};
 \foreach \j in {1,...,6}{
   \draw ({\j/7},0) -- ++(0,-0.07) node[below,inner sep=1pt]
        {\(\tfrac{\j}{7}\)};
 }
 \draw (1,0) -- ++(0,-0.07) node[below,inner sep=1pt] {\(1\)};
 \draw[semithick,dashed] (0,0) -- (1,1);
 \draw[thick] (0,0) -- ({1/7},1) -- ({2/7},0) -- ({3/7},1)
              -- ({4/7},0) -- ({5/7},1) -- ({6/7},0) -- (1,1);
 \draw[semithick,dashed] (0.27,-0.43) -- (0.37,-0.43) node[right] {\(k=1\)};
 \draw[thick] (0.57,-0.43) -- (0.67,-0.43) node[right] {\(k=7\)};
\end{tikzpicture}
\end{center}
Take \(k_2=1\) and \(k_4=7\). We apply \(\psi_{k_\varpi}\) to the percentile
\(F(|u|/\sigma_{X,d})\), cap the result at \(F(1/4)\),
and apply \(4F^{-1}\) to obtain
\begin{equation}
 h_{j,d}(u)=4F^{-1}\!\left(
 \min\left\{\psi_{k_\varpi}\bigl(F(|u|/\sigma_{X,d})\bigr),
            F(1/4)\right\}
 \right).
 \label{eq:simulation-interaction-factor}
\end{equation}
For \(\varpi=2\), \(\psi_1(v)=v\) and \eqref{eq:simulation-interaction-factor}
reduces to \(h_{j,d}(u)=\min\{1,4|u|/\sigma_{X,d}\}\).
Since \(|\xi_d|/\sigma_{X,d}=|Z_d|\), the probability integral transform gives
\(F(|\xi_d|/\sigma_{X,d})\sim\operatorname{Unif}[0,1]\).
For \(k\in\{1,7\}\) and \(v\in[0,1]\), each linear segment of \(\psi_k\)
maps a subinterval of length \(v/k\) onto \([0,v]\). Thus
\begin{equation}
 \Pp\left\{\psi_k\bigl(F(|\xi_d|/\sigma_{X,d})\bigr)\leq v\right\}
 = k\cdot\frac{v}{k}=v.
 \label{eq:simulation-folded-percentile}
\end{equation}
Since the transformed percentile is uniform by
\eqref{eq:simulation-folded-percentile}, \eqref{eq:simulation-interaction-factor} gives
\(h_{j,d}(\xi_d)\overset{\mathrm{law}}{=}\min\{1,4|Z_1|\}\) for every
\(d\in B_j\) and both values of \(\varpi\). Write
\(m_{h,i}=\E\{h_{j,d}(\xi_d)^i\}\) for the first two moments of this
common distribution (\(i=1,2\)).
Independence of the scores then gives the same distribution for
\(G_j^{\rm sim}(X)=\prod_{d\in B_j}h_{j,d}(\xi_d)\) at both values of \(\varpi\).

To separate the main effect of the first score from its interactions
with the other scores, we center each block product by subtracting
\(\E G_j^{\rm sim}(X)=m_{h,1}^{|B_j|}\). We generate
\(Y=f_0(X)+\varepsilon\) with independent \(\varepsilon\sim\operatorname{Normal}(0,\sigma^2)\)
and \(\sigma\in\{0.4,0.8\}\). With
\(\sigma_g^2=\E\{g_1(Z_1)^2\}\), set
\begin{equation}
\begin{aligned}
 &V_\kappa=\sigma_g^2\left\{1+\sum_{j=2}^5 \theta_{j,\rm sim}^2
 \left[m_{h,2}^{|B_j|}-m_{h,1}^{2|B_j|}\right]\right\},\\
 &f_0(X)=\frac{g_1(\xi_1)}{\sqrt{V_\kappa}}
 \left\{1+\sum_{j=2}^5 \theta_{j,\rm sim}\left[G_j^{\rm sim}(X)-m_{h,1}^{|B_j|}\right]\right\}.
\end{aligned}
 \label{eq:simulation-target}
\end{equation}
The block products are mutually independent and independent of \(\xi_1\).
Since \(g_1(\xi_1)\) has mean zero, \(V_\kappa\) is the variance
of the numerator in \eqref{eq:simulation-target}. The normalization gives
unit signal variance across settings. For \((1,2)\) and \((1,4)\),
each block also contributes the same amount to the signal variance,
since the coefficient and the distribution of the block product coincide.

With \(\varpi=2\), faster coefficient decay at \(\kappa=3\)
reduces the share of signal variance carried by \(B_3,B_4,B_5\).
This is the part of the signal lost when we retain only the first
four scores. At \(\kappa=1\), changing from \(\psi_1\) to \(\psi_7\)
multiplies each block factor's right-hand slope at zero by seven.
Both choices of \(\varpi\) give the same factor moments under the
Gaussian scores, so their truncation errors agree at every score
cutoff. This comparison examines how the greater factor variation
affects learning the retained interactions.

We use \(t_N\) from \eqref{eq:estimation-input-range} with \(C_a=1\).
For \(D\in\{1,4,8,16,32\}\), we use the first \(D\) normalized
scores in \eqref{eq:clipped-network-class}, each multiplied by
\(s_d/\sigma_{X,d}=d^{1/5}\), giving
\(d^{1/5}\clip_1\{\xi_d/(t_Ns_d)\}\).
We clip the network output at \(B=3\).
We train each architecture by projected Adam \citep{kingma2015adam}
using 64 observations sampled with replacement per update. The
learning rate decreases linearly from \(0.03\) toward \(0.004\).
After each update we project the weights and biases onto \([-4,4]\)
on this input scale. Absorbing the multipliers \(d^{1/5}\) into the
first layer of \eqref{eq:clipped-network-class} preserves the number
of nonzero weights and gives the fixed bound \(B_w=4\cdot32^{1/5}=8\).
For each architecture, we retain the fit with the smallest clipped
training squared error across starts, checking the loss every 50
updates from the halfway point onward and after the final update. For each \(S\),
we select a single fit by minimizing the same training criterion over
the feasible fits across score cutoffs and hidden-layer architectures.
This numerical search does not guarantee a global minimum over
\(\cF_{S,t_N}\) in \eqref{eq:fixed-erm}.
In each replication, we draw \(N'=10^4\) independent test
inputs \(X'_1,\ldots,X'_{N'}\) from \(P_X\), independently of
the training data. For each selected fit \(\widehat f\), we use the
same test inputs to estimate its excess risk by
\begin{equation}
 \frac{1}{N'}\sum_{j=1}^{N'}
   \{\widehat f(X'_j)-f_0(X'_j)\}^2 .
 \label{eq:simulation-excess-risk}
\end{equation}
We report the mean and Monte Carlo standard error of
\eqref{eq:simulation-excess-risk} across replications.

\subsection{Excess risk as the maximum network size increases}
\label{sec:simulation-results}

We let the maximum network size \(S_N\) grow with \(N\) for the three targets
and both noise levels, using sample sizes \(200,600,1500,3000,6000,12000\).
For \((\kappa,\varpi,\upsilon)=(3,2,2),(1,2,2),(1,4,3)\), set
\(\beta=1\) and take both \(C_t\) and \(L_t\) to be constant.
The corresponding exponents in \eqref{eq:multiscale-tuned-size} are
\((\vartheta,\varsigma_1)=(1,5),(1/2,5),\allowbreak(1/4,3/2)\), respectively.
Substituting these values and \(a=3\) into \eqref{eq:multiscale-tuned-size} gives
\begin{equation}
 \mathsf S_{3,2}(N)=N^{\frac{1}{3}}(\log N)^{\frac{1}{3}},\qquad
 \mathsf S_{1,2}(N)=N^{\frac{1}{2}}(\log N)^{\frac{1}{2}},\qquad
 \mathsf S_{1,4}(N)=N^{\frac{2}{3}}(\log N)^{-\frac{5}{3}}.
 \label{eq:simulation-budget-functions}
\end{equation}
Equation~\eqref{eq:multiscale-tuned-size} determines \(S_N\) up to a multiplicative constant.
We choose this constant for each \(\mathsf S_{\kappa,\varpi}\) in
\eqref{eq:simulation-budget-functions} so that \(S_{200}=57\) in all
three settings. Rounding up to the nearest integer gives
\begin{equation}
 S_N=\left\lceil\frac{57\mathsf S_{\kappa,\varpi}(N)}
                         {\mathsf S_{\kappa,\varpi}(200)}\right\rceil .
 \label{eq:simulation-growth-budget}
\end{equation}
For each score cutoff in Section~\ref{sec:simulation-design}, we compare networks
with one hidden layer, two equal-width hidden layers, or two hidden
layers with the second width equal to the smaller of eight and the
first width. For each shape, we apply the limits \(S_N\) and \(\lfloor S_N/2\rfloor\)
separately, taking the largest feasible first-layer width up to 256
under each limit. We use three starts and
\(\max\{1000,\lceil8N/64\rceil\}\) updates per start.
For one initialization, the first-layer ReLU units change slope at evenly spaced values
of the first processed score on \([-1/t_N,1/t_N]\). The selected \(D\)
can vary across replications and sample sizes. The Gaussian scores
and noise draws are shared across settings.

\begin{figure}[!htbp]
\centering
\includegraphics[width=\linewidth]{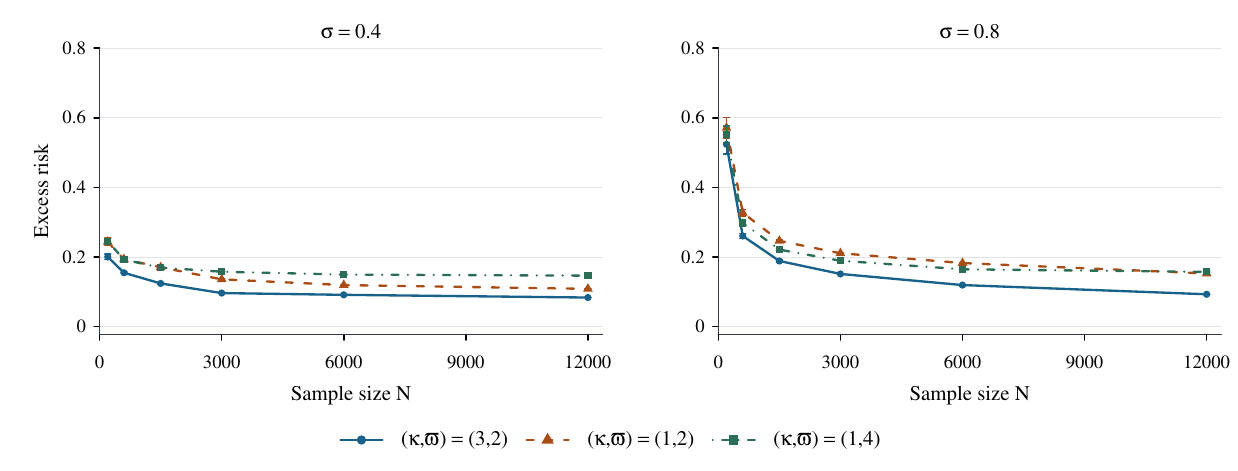}
\caption{Mean excess risk as the sample size \(N\) and maximum network size \(S_N\)
in \eqref{eq:simulation-growth-budget} grow together. Each point
averages the risk of the network selected across score cutoffs and
architectures in each of 50 replications. Both panels use the same
vertical scale. Bars extend one Monte Carlo standard error on either
side.}
\label{fig:simulation-joint-growth}
\end{figure}
Figure~\ref{fig:simulation-joint-growth} shows that mean excess risk
decreases in every setting as \(N\) and \(S_N\) in \eqref{eq:simulation-growth-budget} increase. At both noise
levels, the proportional reduction from \(N=200\) to \(N=12000\) is
largest for \((\kappa,\varpi)=(3,2)\) and smallest for \((1,4)\).
The coefficient tail vanishes for \(D\geq32\), so each target admits any
fixed \(\kappa>0\) with a suitable constant \(C_t\). A larger constant value of \(L_t\) accommodates
the oscillatory factors at \(\varpi=2\).

\subsection{Adaptive selection of the maximum network size}
\label{sec:simulation-budget-selection}

We compare two ways of choosing the maximum network size \(S\).
The first fixes \(S\) by cross-validation (CV) on pilot samples, and the
second selects \(S\) adaptively by \eqref{eq:adaptive-estimator}.
We take \((\kappa,\varpi)=(1,2)\), using
\(N\in\{200,400,600,900,1500\}\) and both noise levels. Each
\((N,\sigma)\) setting has 20 pilot samples and 1,000 paired evaluation
replications, with the pilot data independent of the evaluation data.
Both rules use the same five folds on each pilot sample. When preprocessing
the fitting and held-out inputs, we use the training sample size in
each fold for \(N\) in \eqref{eq:estimation-input-range}.

The two rules share a pool of 40 networks fitted in each pilot fold
or evaluation replication. The pool combines the five score
cutoffs in Section~\ref{sec:simulation-design} with one or two fully
connected hidden layers of common width \(2\), \(4\), \(8\), or \(16\).
We use five random starts and 1,000 updates per start.

\begin{figure}[htbp]
\centering
\includegraphics[width=\linewidth]{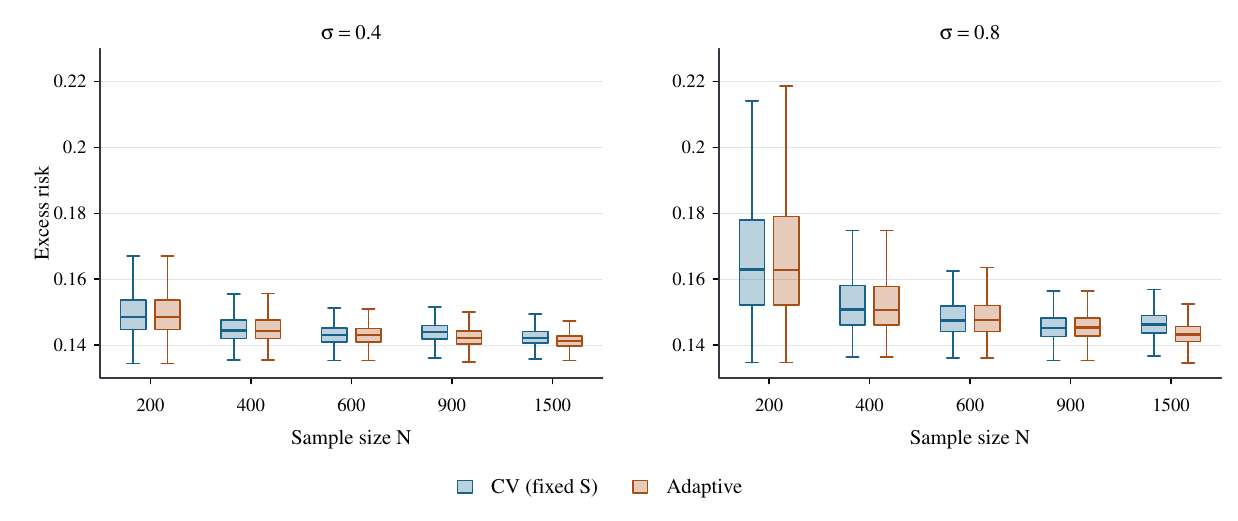}
\caption{Excess risk for the CV and adaptive rules at
\((\kappa,\varpi)=(1,2)\). Each pair of boxes summarizes 1,000
replications with shared training and test samples. Whiskers extend to the most extreme observations within 1.5 interquartile ranges of the
box. }
\label{fig:simulation-budget-selectors}
\end{figure}

For the CV rule, we select \(S\) separately for each
\((N,\sigma)\) setting. The candidate values of \(S\) are the 35 distinct
parameter counts of the candidate networks. We choose the value with
the lowest mean squared prediction error on the held-out pilot folds,
weighting each fold by its validation sample size and breaking ties in
favor of the smaller \(S\). We keep this choice fixed across evaluation
replications for that setting. %
The adaptive rule uses the feasible sizes in \eqref{eq:candidate-network-sizes},
starting at \(S=8\). We apply the criterion in
\eqref{eq:adaptive-estimator} to the fitted networks at \(t=t_N\) with
\(\mathsf L_S=\lceil(\log S)^3\rceil\).
For each setting, pilot cross-validation selects \(\tau_N\) from a
logarithmically spaced grid specified in the simulation code.
Figure~\ref{fig:simulation-budget-selectors} shows the paired excess risk
distributions. At \(\sigma=0.4\), the CV rule selects \(S=19\) at both \(N=900\) and \(N=1500\).
The mean excess risks for the CV
and adaptive rules are
\(0.1442\) and \(0.1426\) at \(N=900\), and
\(0.1423\) and \(0.1413\) at \(N=1500\).
The adaptive rule gives lower mean excess risk in nine of the ten
settings, with the exception at \(N=200\) and \(\sigma=0.8\).

\section{Real data analysis}
\label{sec:wheat-data}

We apply the adaptive FNN to predict wheat protein percentage from whole-grain near-infrared (NIR) spectra. For calibration, each spectrum is paired with a laboratory reference protein percentage obtained by combustion nitrogen analysis of the corresponding ground wheat sample \citep{delwiche1998protein}. The fitted model predicts the protein percentage of a new sample from its NIR spectrum alone \citep{monti2026smartscreening}.

The nonlinear calibration has a physical motivation. At a fixed wavelength and constant absorption, the Beer--Lambert law states that light intensity decreases exponentially with the distance traveled \citep{gardner2018transmission}. Whole wheat scatters near-infrared light, so the detected light has traveled along paths of different lengths \citep{manley1994scattering}. At wavelengths where protein contributes to absorption, increasing protein concentration attenuates longer paths more strongly, making shorter paths account for a larger share of the detected light. Consequently, even the logarithm of measured transmittance can vary nonlinearly with protein concentration \citep{gardner2018transmission}. In a Danish study of grain protein and moisture, \citet{buchmann2001performance} found that neural-network calibrations of near-infrared transmission spectra gave more accurate predictions overall than partial least squares calibrations. These considerations motivate allowing the conditional mean in \eqref{eq:model} to depend nonlinearly on the spectrum.

\begin{figure}[!htbp]
\centering
\includegraphics[width=\linewidth]{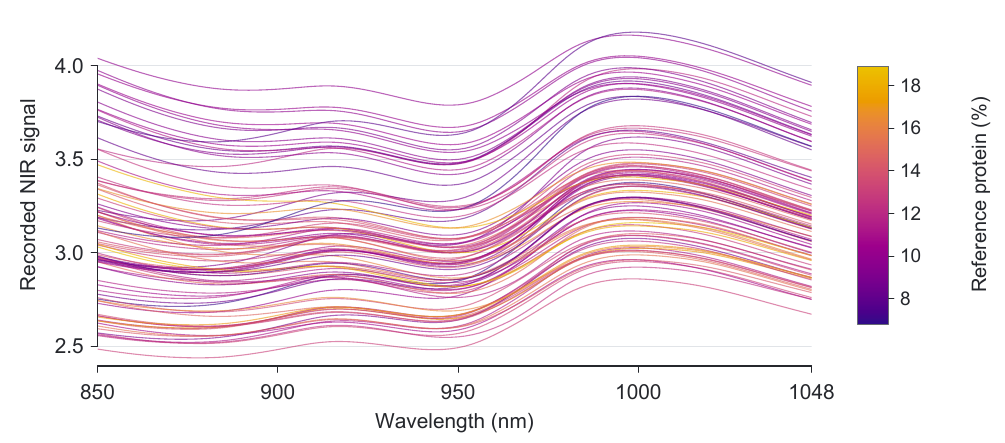}
\caption{Original near-infrared spectra from the 1993--1995 calibration set.
Each observed wheat class and crop year contributes seven spectra selected
across the reference protein ranks. Color indicates the reference protein
percentage at 12\% moisture.}
\label{fig:wheat-spectra}
\end{figure}

We compare the predictive accuracy of the adaptive FNN with that of
principal component regression (PCR) \citep{hall2007methodology},
partial least squares (PLS) \citep{delaigle2012methodology},
additive splines \citep{muller2008functional,wang2026robustadditive},
and reproducing kernel Hilbert space (RKHS) regression with a Gaussian
kernel \citep{preda2007regression}.
We select the FNN size by complexity-penalized least squares
as in \eqref{eq:adaptive-estimator}.
The USDA Wheat Protein Calibration Data \citep{usda2026wheatprotein}
include 2,400 spectra from six wheat classes, measured on a Foss
Infratec 1225, and separately measured protein concentrations at
12\% moisture. Figure~\ref{fig:wheat-spectra} shows samples from
the calibration set.

We fit the models on \(N=1{,}289\) spectra from 1993--1995 and use 580
spectra from 1996 for validation. The 530 spectra from 1997 were held out.
We use the original spectral readings at 100 wavelengths from 850 to
1048 nm. In each comparison, every method receives the same first
\(D\) principal-component scores, with \(D\in\{8,16,24\}\). We estimate the
principal components and standardize the scores using the fitting set, then clip
the standardized scores at \(\pm4\). Writing \(s_d\) for the fitting-set
standard deviation of score \(d\), the FNN uses
\(d^{-3/4}\clip_1\{\xi_d/(4s_d)\}\). This corresponds to
\eqref{eq:clipped-network-class} with \(t=4\), since the first layer
can absorb \(d^{-3/4}\) without increasing the weight bound.
The fitting-set protein
percentages \(Y\) lie in \([0,25]\), so the rescaled response
\((Y-12.5)/12.5\) lies in \([-1,1]\).

We fit one- and two-hidden-layer ReLU networks with widths in
\(\{2,4,8,16\}\) and maximum network sizes \(S\in\{32,64,128,256\}\).
For each architecture, we run Adam for 2,000 steps from each of 12
random initializations, projecting all weights and biases onto
\([-4,4]\) after every step. For each \(S\), let \(f(X_i)\) denote a feasible network's
prediction clipped to \([-1,1]\). We retain the network with the
smallest mean squared error on the fitting set,
\(\frac{1}{N}\sum_{i=1}^N\{(Y_i-12.5)/12.5-f(X_i)\}^2\).%

PCR fits ordinary least squares on the \(D\) scores, and PLS forms
supervised components from the same scores. For the additive model,
we expand each score in a natural cubic spline basis and fit the
coefficients by least squares. RKHS regression uses the full Gaussian
kernel matrix and a squared RKHS norm penalty. At each \(D\), we choose
the PLS component count,
spline basis size, and the kernel bandwidth and ridge parameter by
minimizing the root mean squared error (RMSE) on the 1996 validation set.
For scoring, we clip each prediction to \([-1,1]\) on the rescaled
response scale and transform it back to a protein percentage.
The adaptive FNN and the Gaussian-kernel RKHS regression give nearly
identical validation RMSEs at \(D=8\). The RKHS fit has the
lowest RMSE at \(D=16\), and the adaptive FNN has the lowest at \(D=24\)
(see Table~\ref{tab:wheat-validation-results}). %

\begin{table}[htbp]
\centering
\caption{Validation RMSE (bootstrap SD) for wheat-protein prediction,
in percentage points. All methods use the same first \(D\) scores at
each cutoff. We resample validation specimens within wheat classes
10,000 times with the fitted models held fixed.}
\label{tab:wheat-validation-results}
\begin{tabular}{@{}lrrr@{}}
\hline
\multicolumn{1}{@{}c}{Method} & \multicolumn{1}{c}{\(D=8\)}
  & \multicolumn{1}{c}{\(D=16\)} & \multicolumn{1}{c@{}}{\(D=24\)} \\
\hline
Adaptive FNN & \textbf{0.4847} (0.0133) & 0.2398 (0.0093) & \textbf{0.2244} (0.0096) \\
RKHS regression with Gaussian kernel & 0.4854 (0.0128) & \textbf{0.2302} (0.0077) & 0.2431 (0.0135) \\
Additive score spline & 0.5825 (0.0156) & 0.3336 (0.0125) & 0.3016 (0.0113) \\
Principal component regression & 0.5914 (0.0157) & 0.3722 (0.0197) & 0.3486 (0.0172) \\
Partial least squares & 0.5914 (0.0157) & 0.3720 (0.0194) & 0.3472 (0.0172) \\
\hline
\end{tabular}
\end{table}

\section{Conclusion}
\label{sec:conclusion}
We have studied how large an FNN needs
to be to predict a scalar response from a curve. A curve may require
many scores to describe it well, yet only some combinations of these
scores may contribute appreciably to the response. The anchored tensor
representation links the strength of these joint effects to the
prediction accuracy an FNN can achieve with a given sample size.
Our framework allows interactions of arbitrarily high order.
The excess risk of an FNN estimator can decrease at the same polynomial rate as in
univariate regression with a regression function as smooth as the
individual factors. We identify how quickly the collective contribution
of interactions involving later scores must decline to attain this rate.
Two interactions of the same order can differ in how sensitive they
are to changes in individual scores. Allowing many factors to vary
rapidly can raise the decay threshold. Below that threshold, no
estimator can attain the univariate rate uniformly over the class.

We also adapt the FNN to the range of inputs. As the sample grows,
we widen the range of values retained for each score. This lets us
accommodate functional predictors with unbounded support while
preserving the polynomial rate under some mild tail assumptions.
The theory shows how to choose the maximum network size for a given
sample size by balancing approximation accuracy against the uncertainty
of estimating the regression functional. Up to logarithmic factors,
our FNNs achieve the best possible approximation rate under the stated
network constraints, and the FNN estimator attains the minimax excess
risk rate over all estimators.
Our penalized least-squares procedure selects the maximum network
size from a set of candidates whose cardinality grows only
logarithmically with the sample size.
The procedure requires no prior knowledge of which scores interact,
how smooth the factors are, or how rapidly interactions involving
later scores decay, making it useful when little is known about
the response mechanism.

More broadly, the anchored tensor framework offers a new perspective
on the design and theoretical analysis of FNNs for functional data.
For example, in classification and quantile regression with functional
predictors, it could guide the choice of network size and help determine
how accurately an FNN can estimate class probabilities and conditional
quantiles for a given sample size. Natural extensions include
function-on-function regression and models with multiple functional
predictors, multiple functional responses, or both. Another important
question is when an FNN can improve prediction by learning features
of the input curves that are informative for several responses.
We will pursue these directions in future work.

\bibliographystyle{agsm}
\bibliography{main}

@article{muller2008functional,
  title={Functional Additive Models},
  author={M{\"u}ller, Hans-Georg and Yao, Fang},
  journal={Journal of the American Statistical Association},
  volume={103},
  number={484},
  pages={1534--1544},
  year={2008},
  publisher={Taylor \& Francis},
  doi={10.1198/016214508000000751}
}

@article{cao2025statistical,
  title={Statistical Learning for Functional Data},
  author={Cao, Jiguo and Wu, Sidi and Nanshan, Muye and Shi, Haolun and Wang, Liangliang},
  journal={Annual Review of Statistics and Its Application},
  volume={13},
  year={2026},
  pages={149--174},
  publisher={Annual Reviews}
}

@article{yao2010functional,
  title={Functional Quadratic Regression},
  author={Yao, Fang and M{\"u}ller, Hans-Georg},
  journal={Biometrika},
  volume={97},
  number={1},
  pages={49--64},
  year={2010},
  publisher={Oxford University Press},
  doi={10.1093/biomet/asp069}
}

@article{hall2007methodology,
  title   = {Methodology and Convergence Rates for Functional Linear Regression},
  author  = {Hall, Peter and Horowitz, Joel L.},
  journal = {The Annals of Statistics},
  volume  = {35},
  number  = {1},
  pages   = {70--91},
  year    = {2007},
  doi     = {10.1214/009053606000000957}
}

@article{vandegeer2001least,
  title   = {Least Squares Estimation with Complexity Penalties},
  author  = {van de Geer, Sara A.},
  journal = {Mathematical Methods of Statistics},
  volume  = {10},
  number  = {3},
  pages   = {355--374},
  year    = {2001}
}

@inproceedings{jiao2027relu,
  title={{ReLU} Neural Network Approximation to Smooth Functional Operator: {Dimensional} Decay and Error Analysis},
  author={Jiao, Shuhao},
  booktitle={The Fifteenth International Conference on Learning Representations ({ICLR})},
  year={2027},
  note={To appear},
  doi={https://openreview.net/forum?id=fhJE446OXg}
}

@article{cai2006prediction,
  title={Prediction in functional linear regression},
  author={Cai, T Tony and Hall, Peter},
   journal={The Annals of Statistics},
   volume={34},
  number={5},
  pages={2159--2179},
  year={2006}
}

@article{song2023nonlinear,
  title={Approximation of Nonlinear Functionals Using Deep {ReLU} Networks},
  author={Song, Linhao and Fan, Jun and Chen, Di-Rong and Zhou, Ding-Xuan},
  journal={Journal of Fourier Analysis and Applications},
  volume={29},
  number={4},
  pages={50},
  year={2023},
  doi={10.1007/s00041-023-10027-1}
}

@article{song2023smooth,
  title={Approximation of Smooth Functionals Using Deep {ReLU} Networks},
  author={Song, Linhao and Liu, Ying and Fan, Jun and Zhou, Ding-Xuan},
  journal={Neural Networks},
  volume={166},
  pages={424--436},
  year={2023},
  doi={10.1016/j.neunet.2023.07.012}
}

@article{shi2025nonlinear,
  title={Nonlinear functional regression by functional deep neural network with kernel embedding},
  author={Shi, Zhongjie and Fan, Jun and Song, Linhao and Zhou, Ding-Xuan and Suykens, Johan AK},
  journal={Journal of Machine Learning Research},
  volume={26},
  number={284},
  pages={1--49},
  year={2025}
}

@article{ferraty2004nonparametric,
  title={Nonparametric models for functional data, with application in regression, time series prediction and curve discrimination},
  author={Ferraty, F and Vieu, Ph},
  journal={Nonparametric Statistics},
  volume={16},
  number={1--2},
  pages={111--125},
  year={2004},
  publisher={Taylor \& Francis}
}

@article{chagny2016adaptive,
  title={Adaptive estimation in the functional nonparametric regression model},
  author={Chagny, Ga{\"e}lle and Roche, Angelina},
  journal={Journal of Multivariate Analysis},
  volume={146},
  pages={105--118},
  year={2016},
  publisher={Elsevier}
}

@article{reiss2017penalized,
  title={Penalized nonparametric scalar-on-function regression via principal coordinates},
  author={Reiss, Philip T and Miller, David L and Wu, Pei-Shien and Hua, Wen-Yu},
  journal={Journal of Computational and Graphical Statistics},
  volume={26},
  number={3},
  pages={569--578},
  year={2017},
  publisher={Taylor \& Francis}
}

@article{lian2012convergence,
  title={Convergence of nonparametric functional regression estimates with functional responses},
  author={Lian, Heng},
  journal={Electronic Journal of Statistics},
  volume={6},
  pages={1373--1391},
  year={2012},
  doi={10.1214/12-EJS716}
}

@article{yan2025deep,
  title={Deep regression for repeated measurements},
  author={Yan, Shunxing and Yao, Fang and Zhou, Hang},
  journal={Journal of the American Statistical Association},
  volume={120},
  number={552},
  pages={2461--2472},
  year={2025},
  publisher={Taylor \& Francis}
}

@article{thind2023deep,
  title={Deep learning with functional inputs},
  author={Thind, Barinder and Multani, Kevin and Cao, Jiguo},
  journal={Journal of Computational and Graphical Statistics},
  volume={32},
  number={1},
  pages={171--180},
  year={2023},
  publisher={Taylor \& Francis}
}

@inproceedings{yao2021deep,
  title={Deep learning for functional data analysis with adaptive basis layers},
  author={Yao, Junwen and Mueller, Jonas and Wang, Jane-Ling},
  booktitle={International Conference on Machine Learning},
  pages={11898--11908},
  year={2021},
  organization={PMLR}
}

@article{dick2014infinite,
  author={Dick, Josef and Gnewuch, Michael},
  title={Infinite-dimensional integration in weighted {Hilbert} spaces: anchored decompositions, optimal deterministic algorithms, and higher order convergence},
  journal={Foundations of Computational Mathematics},
  volume={14},
  number={5},
  pages={1027--1077},
  year={2014},
  doi={10.1007/s10208-014-9198-8}
}

@article{reinhardt2026statistical,
  author={Reinhardt, Niklas and Wang, Sven and Zech, Jakob},
  title={Statistical Learning Theory for Neural Operators},
  journal={Journal of Machine Learning Research},
  volume={27},
  number={102},
  pages={1--82},
  year={2026},
}

@article{hoang2026minimax,
  author={Hoang, Ly Duc and Wang, Sven and Zech, Jakob},
  title={Minimax Operator Learning for Holomorphic Maps between Hilbert Spaces},
  journal={arXiv preprint arXiv:2610.07295},
  year={2026},
  doi={10.48550/arXiv.2610.07295}
}

@article{manley1994scattering,
  author={Manley, M. and McGill, A. E. J. and Osborne, B. G.},
  title={The Effect of Light Scattering on {NIR} Reflectance and Transmittance Spectra of Wheat},
  journal={Journal of Near Infrared Spectroscopy},
  volume={2},
  number={2},
  pages={93--99},
  year={1994},
  doi={10.1255/jnirs.36}
}

@article{gardner2018transmission,
  author={Gardner, Craig M.},
  title={Transmission versus Reflectance Spectroscopy for Quantitation},
  journal={Journal of Biomedical Optics},
  volume={23},
  number={1},
  pages={018001},
  year={2018},
  doi={10.1117/1.JBO.23.1.018001}
}

@article{delwiche1998protein,
  author={Delwiche, Stephen R. and Pierce, Richard O. and Chung, Okkyung K. and Seabourn, Bradford W.},
  title={Protein Content of Wheat by Near-Infrared Spectroscopy of Whole Grain: Collaborative Study},
  journal={Journal of AOAC International},
  volume={81},
  number={3},
  pages={587--603},
  year={1998},
  doi={10.1093/jaoac/81.3.587}
}

@article{long2013optical,
  author={Long, D. S. and McCallum, J. D. and Scharf, P. A.},
  title={Optical-Mechanical System for On-Combine Segregation of Wheat by Grain Protein Concentration},
  journal={Agronomy Journal},
  volume={105},
  number={6},
  pages={1529--1535},
  year={2013},
  doi={10.2134/agronj2013.0206}
}

@article{buchmann2001performance,
  author={B{\"u}chmann, Nils Bo and Josefsson, Henrik and Cowe, Ian A.},
  title={Performance of {European} Artificial Neural Network ({ANN}) Calibrations for Moisture and Protein in Cereals Using the {Danish} Near-Infrared Transmission ({NIT}) Network},
  journal={Cereal Chemistry},
  volume={78},
  number={5},
  pages={572--577},
  year={2001},
  doi={10.1094/CCHEM.2001.78.5.572}
}

@misc{usda2026wheatprotein,
  author={{USDA Agricultural Marketing Service}},
  title={Wheat Protein Determinations},
  year={n.d.},
  howpublished={\url{https://www.ams.usda.gov/services/fgis/standardization/wheat-protein}},
  note={Accessed 6 December 2026}
}

@article{rossi2005functional,
  title={Functional multi-layer perceptron: a non-linear tool for functional data analysis},
  author={Rossi, Fabrice and Conan-Guez, Brieuc},
  journal={Neural Networks},
  volume={18},
  number={1},
  pages={45--60},
  year={2005},
  doi={10.1016/j.neunet.2004.07.001}
}

@article{rossi2005representation,
  title={Representation of functional data in neural networks},
  author={Rossi, Fabrice and Delannay, Nicolas and Conan-Guez, Brieuc and Verleysen, Michel},
  journal={Neurocomputing},
  volume={64},
  pages={183--210},
  year={2005},
  doi={10.1016/j.neucom.2004.11.012}
}

@article{rao2023nonlinear,
  title={Nonlinear functional modeling using neural networks},
  author={Rao, Aniruddha Rajendra and Reimherr, Matthew},
  journal={Journal of Computational and Graphical Statistics},
  volume={32},
  number={4},
  pages={1248--1257},
  year={2023},
  doi={10.1080/10618600.2023.2165498}
}

@article{liu2024deep,
  title={Deep nonparametric estimation of operators between infinite dimensional spaces},
  author={Liu, Hao and Yang, Haizhao and Chen, Minshuo and Zhao, Tuo and Liao, Wenjing},
  journal={Journal of Machine Learning Research},
  volume={25},
  number={24},
  pages={1--67},
  year={2024}
}

@inproceedings{ruegamer2024functional,
  title={A functional extension of semi-structured networks},
  author={R{\"u}gamer, David and Liew, Bernard X. W. and Altai, Zainab and St{\"o}cker, Almond},
  booktitle={Advances in Neural Information Processing Systems},
  volume={37},
  pages={129888--129913},
  year={2024},
  publisher={Curran Associates, Inc.},
  doi={10.52202/079017-4126}
}

@inproceedings{zhou2026deep,
  title={Deep neural network regression with functional covariates},
  author={Zhou, Hang and Hong, Ju-Sheng and Ding, Xiucai and Wang, Jane-Ling},
  booktitle={Proceedings of the 43rd International Conference on Machine Learning},
  series={Proceedings of Machine Learning Research},
  volume={306},
  pages={164978--164998},
  year={2026},
  publisher={PMLR}
}

@article{chen2021hanson,
  title={Hanson--Wright inequality in {Hilbert} spaces with application to {K}-means clustering for non-{Euclidean} data},
  author={Chen, Xiaohui and Yang, Yun},
  journal={Bernoulli},
  volume={27},
  number={1},
  pages={586--614},
  year={2021},
  doi={10.3150/20-BEJ1251}
}

@article{lin2000tensor,
  author = {Lin, Yi},
  title = {Tensor product space {ANOVA} models},
  journal = {The Annals of Statistics},
  year = {2000},
  volume = {28},
  number = {3},
  pages = {734--755},
  doi = {10.1214/aos/1015951996}
}

@inproceedings{kingma2015adam,
  title={{Adam}: A Method for Stochastic Optimization},
  author={Kingma, Diederik P. and Ba, Jimmy},
  booktitle={International Conference on Learning Representations},
  year={2015}
}

@article{delaigle2012methodology,
  title={Methodology and Theory for Partial Least Squares Applied to Functional Data},
  author={Delaigle, Aurore and Hall, Peter},
  journal={The Annals of Statistics},
  volume={40},
  number={1},
  pages={322--352},
  year={2012},
  doi={10.1214/11-AOS958}
}

@article{wang2026robustadditive,
  title={Robust Selection and Estimation for Sparse Multivariate Functional Nonparametric Additive Models via Regularized {Huber} Regression},
  author={Wang, Yilun and Xue, Yuan and Li, Yujie and Li, Gaorong},
  journal={Journal of Computational and Applied Mathematics},
  volume={476},
  pages={117104},
  year={2026},
  doi={10.1016/j.cam.2025.117104}
}

@article{monti2026smartscreening,
  title={Smart Screening of Durum Wheat: A Comparative Study of {NIR} Portable Sensors for Protein and Moisture Content},
  author={Monti, M. and Pellacani, S. and Strani, L. and D'Alessandro, A. and Cocchi, M. and Giussani, B. and Durante, C.},
  journal={Microchemical Journal},
  volume={220},
  pages={116378},
  year={2026},
  doi={10.1016/j.microc.2025.116378}
}

@article{preda2007regression,
  author={Preda, Cristian},
  title={Regression models for functional data by reproducing kernel {Hilbert} spaces methods},
  journal={Journal of Statistical Planning and Inference},
  volume={137},
  number={3},
  pages={829--840},
  year={2007},
  doi={10.1016/j.jspi.2006.06.011}
}

\end{document}